\documentclass[preprint,12pt]{elsarticle}

\usepackage{amssymb}
\usepackage{amsmath}
\usepackage{algorithm}
\usepackage{algorithmic}
\usepackage{booktabs}
\usepackage{arydshln}
\usepackage{multirow}
\usepackage{xcolor}
\usepackage{colortbl}
\usepackage{caption}
\usepackage{graphicx}
\usepackage{soul}
\definecolor{changegray}{gray}{0.92}
\usepackage{graphicx} 
\usepackage{subcaption} 
\usepackage{pifont}
\newcommand{\cmark}{\ding{51}}%
\newcommand{\xmark}{\ding{55}}%
\usepackage{colortbl}
\usepackage{xcolor}
\definecolor{highlightrow}{RGB}{235, 245, 255} 
\definecolor{gaincolor}{RGB}{0, 150, 0}       
\usepackage{booktabs}
\usepackage{colortbl}
\usepackage{xcolor}
\usepackage{graphicx} 
\usepackage{pifont}   

\definecolor{rowgray}{gray}{0.95}
\definecolor{gaincolor}{RGB}{0, 140, 0}

\newcommand{\val}[2]{%
  \textbf{#1}%
  \hspace{0.2em}%
  \textcolor{gaincolor}{\scriptsize\textbf{+#2}}%
}

\usepackage{lineno}
\journal{arXiv}

\begin{document}

\begin{frontmatter}




\title{Learning to Be Biased: Controlled Bias Specialization for Debiased Image Classification}

\author[addr]{Divyaansh Mertia\fnref{fn1}}
\ead{p25cs0004@iitj.ac.in}

\author[addr]{Pratik Mazumder\corref{cor1}\fnref{fn1}}
\ead{pratikm@iitj.ac.in}

\cortext[cor1]{Corresponding author.}
\fntext[fn1]{The two authors have contributed equally.}

\affiliation[addr]{organization={Indian Institute of Technology Jodhpur, India},
            city={Jodhpur},
            postcode={342030}, 
            state={Rajasthan},
            country={India}}

\begin{abstract}

Deep neural networks exhibit a strong inductive bias towards simplicity, often latching onto spurious correlations such as background texture or color that act as confounding cues during prediction. This reliance is particularly acute in datasets dominated by bias-aligned samples, where such shortcuts minimize training error efficiently but severely hamper generalization to bias-conflicting instances where the correlations break down. Traditional mitigation strategies typically employ a dual-model framework where a biased model passively identifies difficult samples to guide the training of a debiased classification model. However, this passive approach often fails to fully isolate the bias, as the biased model is not explicitly penalized for learning task-relevant features. In this work, we introduce Bias Enforcement (BEN), a novel training paradigm that actively amplifies the inductive bias of the biased model to enforce a cleaner separation of features. Unlike methods that rely on rigid architectural pruning or expensive contrastive negative mining, BEN employs a Relative Bias Score (RBS) to modify the optimization trajectory of the biased model. This score dynamically upweights samples that are statistically distinguishable via spurious cues but challenging for the target task, compelling the biased model to specialize intensely in spurious patterns. By transforming the biased model into a highly specialized shortcut expert, we effectively immunize the debiased model against confounding features, allowing it to focus exclusively on invariant representations. The proposed approach seamlessly augments existing reweighting frameworks. Empirical evaluations demonstrate that BEN significantly improves the performance of state-of-the-art techniques, highlighting the untapped potential of optimizing the biased branch itself.
\end{abstract}

\begin{graphicalabstract}

    \includegraphics[width=\textwidth]{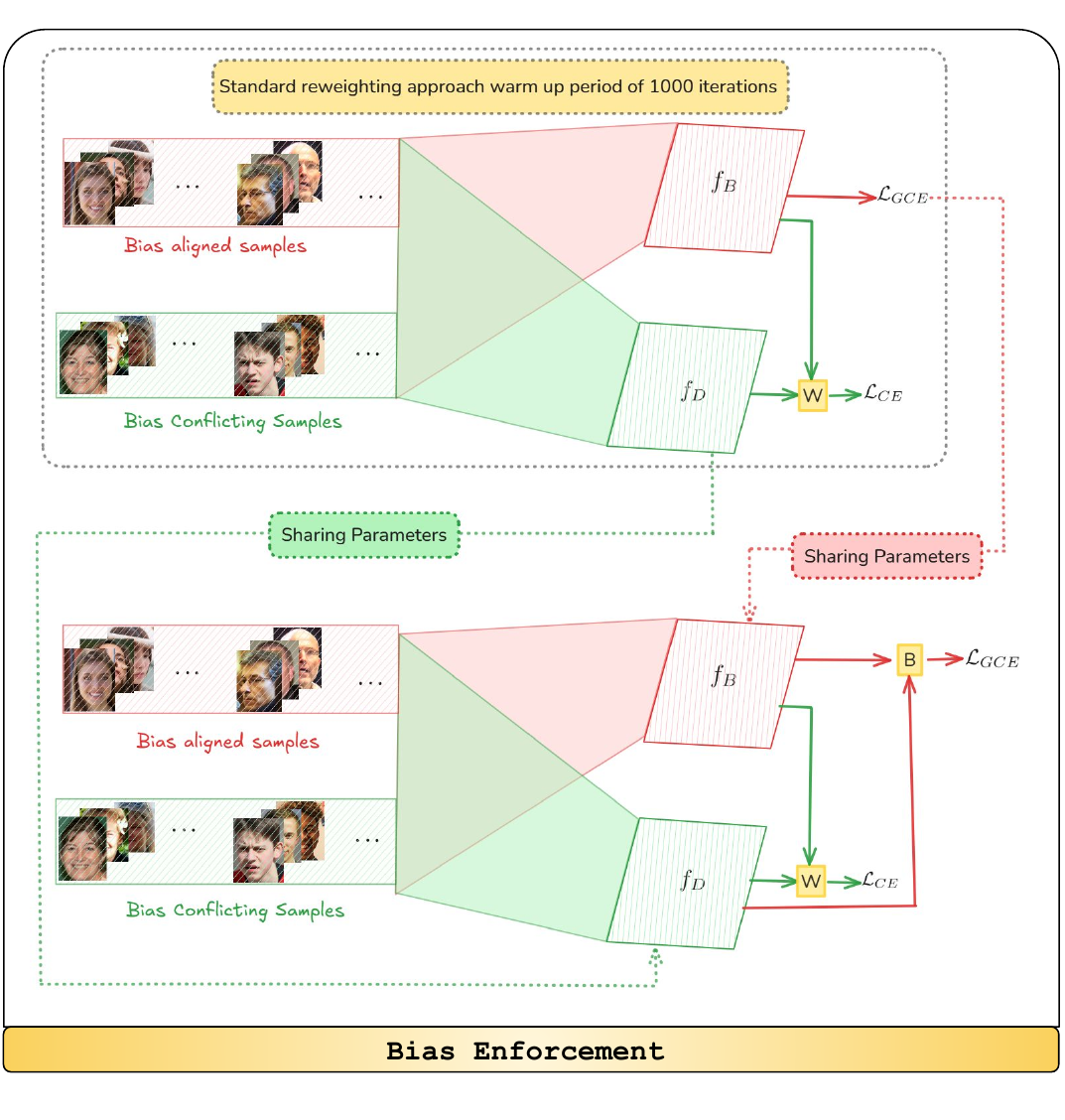}
  
\end{graphicalabstract}

\begin{highlights}
\item Proposes for the first time a \texttt{B}ias \texttt{EN}forcement training strategy for bias mitigation.
\item Can easily augment existing reweighting-based bias-mitigation methods.
\item Significantly improves the performance of reweighting-based bias-mitigation methods.
\end{highlights}


\end{frontmatter}

\section{Introduction}

Deep image classifiers frequently achieve low training error by exploiting spurious correlations between the target attribute and co-occurring but semantically irrelevant bias attributes, such as background texture or color~\citep{Torrabla}. These \textit{bias-aligned} patterns act as shortcuts: they minimize training loss rapidly yet fail to generalize to \textit{bias-conflicting} samples in which the correlation no longer holds. When a training set predominantly pairs, for instance, dogs with light fur and cats with dark fur, the network may treat pixel intensity as the discriminative cue and relegate object shape to a secondary role. Because bias-aligned samples typically dominate the training distribution, the resulting failures are systematic rather than incidental, and they can perpetuate unfair or incorrect decisions in high-stakes applications. 

We study bias mitigation in the realistic and demanding setting where the type of bias is unknown and no bias-attribute labels are available. The difficulty is rooted in the training dynamics of deep networks, which exhibit a pronounced inductive bias toward simplicity: simpler patterns are learned first, and harder concepts are deferred to later stages of optimization~\cite{pmlr-v97-lee19f,Arpit2017ACL,Morcos2018InsightsOR}. As Nam et al.~\cite{lff} observe, this behavior makes the impact of a bias a function of its learnability. A bias is \textit{benign} when its defining features are more complex than those relevant to the target task, so that the network naturally prioritizes the task and performance is largely unaffected. Conversely, a bias is \textit{malignant} when its features are simpler or more statistically prominent, and therefore easier to learn; here the network latches onto the spurious correlation, sharply degrading accuracy on bias-conflicting data and necessitating explicit mitigation.

To counter malignant bias, the field has largely converged on the dual-model reweighting framework of Nam et al.~\cite{lff}. A \textit{biased model} $f_B$ is trained to capture the dataset's shortcuts, and its error profile is used to modulate the training of a \textit{debiased model} $f_D$. The premise is that samples correctly classified by $f_B$ are likely simple and bias-aligned, and should be down-weighted, compelling $f_D$ to concentrate on the scarce and challenging bias-conflicting instances.

The effectiveness of this paradigm hinges on the quality of the biased model. Existing methods typically treat $f_B$ passively, training it with the Generalized Cross Entropy (GCE) loss~\cite{GCE} in the expectation that it will converge to the bias of its own accord. We argue that this is often insufficient: without explicit enforcement, $f_B$ tends to absorb a mixture of spurious and robust features, yielding a diluted and noisy guidance signal. While Lee et al.~\cite{ensemble} amplify bias through data-level ensemble selection, the possibility of intensifying bias directly through the \emph{optimization dynamics} of $f_B$ remains largely unexplored.

We introduce \textbf{Bias Enforcement (BEN)}, a training paradigm that moves beyond passive estimation by actively enforcing bias retention in $f_B$. At its core is a \textbf{Relative Bias Score (RBS)} that dynamically reshapes the optimization trajectory of the biased model, up-weighting samples that are separable through spurious cues and thereby driving $f_B$ to specialize in the dataset's shortcuts. Although deliberately intensifying bias may appear counter-intuitive, a more sharply specialized $f_B$ fails more consistently on bias-conflicting samples and therefore produces a cleaner, more discriminative reweighting signal for $f_D$. By transforming the biased model into a highly specialized ``shortcut expert,'' BEN widens the separation between bias-aligned and bias-conflicting samples, reduces $f_D$'s reliance on confounding cues, and improves its robustness.

BEN is designed as a backbone-agnostic module that augments existing reweighting frameworks with minimal modification. Across standard benchmarks: Colored MNIST, Biased FFHQ, and Dogs vs.\ Cats. BEN consistently improves state-of-the-art debiasing methods, confirming that strategically optimizing the biased branch is a key ingredient for robust debiasing.

In summary, the main contributions of our work are as follows:
\begin{itemize}
    \item We introduce \texttt{B}ias \texttt{EN}forcement (BEN), a novel strategy to explicitly and dynamically intensify the bias learned by the biased model ($f_B$) during its concurrent training within a two-model debiasing framework. 
    \item We demonstrate that by making $f_B$ a more specialized ``bias expert" through our \texttt{B}ias \texttt{EN}forcement approach, it provides stronger and more discriminative signals for guiding the training of the debiased model ($f_D$). This significantly enhances $f_D$'s ability to learn from challenging bias-conflicting samples.
    \item The proposed \texttt{B}ias \texttt{EN}forcement approach is designed as a complementary module that can be readily integrated into existing reweighting-based debiasing pipelines. 
    
    \item We experimentally demonstrated that bias mitigation approaches integrated with the proposed approach achieve improved performance over existing reweighting-based debiasing methods on several benchmark datasets, underscoring the efficacy of strategically intensifying bias in $f_B$.

\end{itemize}

\section{Related Work}
\label{sec:related}

Deep neural networks are well known to exploit spurious correlations in training data, relying on shortcut features that are predictive during training but fail to generalize under distribution shift. Such behavior degrades robustness which could be fatal in situations such as criminal-justice risk assessment~\cite{recidivismxai} and can produce unfair predictions when shortcut attributes correlate with sensitive characteristics or environmental factors. Existing bias-mitigation methods differ primarily in whether they rely on prior knowledge of the bias or instead infer it implicitly from training dynamics. We review both categories to position the proposed Bias Enforcement (BEN) framework.

\subsection{Approaches Leveraging Prior Bias Information}

A major line of research assumes that the bias source is known \emph{a priori}, whether through protected-attribute labels, predefined groups, domain annotations, or explicit assumptions about the shortcut mechanism. Within this setting, \emph{fair representation learning} seeks features that retain task-relevant semantics while discarding information correlated with the bias attribute. Kim et al.~\cite{kim2019learning} minimize the mutual information between representations and known bias attributes through an auxiliary prediction branch, and Tartaglione et al.~\cite{tartaglione2021end} disentangle task-relevant and bias-related factors via dedicated objectives. More recent contrastive formulations suppress sensitive-attribute correlations while preserving discriminative semantics under domain shift, both through triple-contrastive learning with learnable perturbations~\cite{triplecontrastive} and, more broadly, through self-supervised objectives that improve robustness to class imbalance and distributional skew~\cite{contrastivesurvey}. The same disentanglement principle extends beyond vision: in graph-based recommendation, popularity bias has been separated from genuine item quality through an edge-classification scheme with cost-sensitive reweighting, improving fairness while preserving accuracy~\cite{fairrecedge}. A complementary thread reformulates the training objective itself rather than the representation: GroupDRO~\cite{sagawa2020distributionally} minimizes the worst-group empirical risk across predefined groups, while adaptive fairness-aware losses dynamically emphasize disadvantaged groups during optimization~\cite{fosteringfairness}. This philosophy extends naturally to non-stationary settings, where fairness must be preserved as the data distribution drifts; recent work maintains long-term fairness in online and changing environments through disentangled representations and constrained online optimization~\cite{dualdisentangle}.

A second family encodes prior assumptions about the \emph{specific shortcut mechanism}. Geirhos et al.~\cite{geirhos2018} showed that conventional CNNs are strongly texture-biased and countered this with Stylized ImageNet~\cite{7780634}, in which style transfer disrupts local texture statistics to promote reliance on object shape. Wang et al.~\cite{wang2019learning} suppressed texture cues using gray-level co-occurrence matrix features~\cite{4309314} combined with gradient reversal and orthogonality constraints, and Bahng et al.~\cite{bahng2020rebias} introduced ReBias, in which a deliberately low-capacity network absorbs superficial cues such as color or texture so that the primary classifier is pushed toward complementary semantics. Related ideas mitigate sensitive-attribute leakage in generative models by perturbing the latent priors of pre-trained GANs without retraining the generator~\cite{ganbias}, and address cross-domain bias through pseudo-label refinement, domain-style calibration, and uncertainty-aware learning under distribution shift~\cite{ssdgdomain}. When the bias instead manifests as class imbalance, a directly observable form of distributional skew where data-level rebalancing offers a complementary remedy, for example through genetic-algorithm-guided synthetic oversampling coupled with deep convolutional classification~\cite{gasmote}, or clustering-based adaptive undersampling with ensemble aggregation~\cite{cau2ensemble}. Effective as they are, all of these approaches presuppose some form of prior knowledge like attribute labels, group structure, domain annotations, or an explicit hypothesis about the shortcut---which is frequently unavailable or incomplete in practice. This limitation motivates methods that infer shortcut correlations directly from model behavior, without explicit bias supervision.

\subsection{Approaches That Do not Require Prior Bias Knowledge}

To overcome the limitations of bias-supervised approaches, recent work has explored bias mitigation without requiring protected attribute labels. These methods instead rely on training dynamics or model behavior to implicitly identify bias, making them more applicable in realistic settings where bias annotations are unavailable.

A particularly influential family of approaches in this setting is reweighting-based debiasing, which leverages differences in sample difficulty to identify bias. A representative method in this family is the \textit{Learning from Failure} (LfF) framework proposed by Nam et al.~\cite{lff}, which is based on two empirical observations: (1) neural networks tend to learn simple bias-aligned patterns earlier in training, and (2) models that rely on such shortcuts incur higher loss on bias-conflicting samples. Based on this behavior, LfF trains two models simultaneously: a biased model ($f_B$) that captures shortcut correlations and a debiased model ($f_D$) that uses the biased model's loss to reweight samples and emphasize bias-conflicting examples.

Several works have extended this paradigm. Lee et al.~\cite{ensemble} introduced a selection strategy using an ensemble of biased models to more reliably identify bias-aligned samples. By training a final specialized biased model only on these identified aligned samples, they further amplify the intended bias and more cleanly separate the ``noise'' of bias-conflicting samples. Arora et al.~\cite{hybrid} pursue a data-augmentation route, generating hybrid samples that combine bias-aligned and bias-conflicting characteristics.

A recurring limitation, however, is that these methods assume the biased model converges to spurious correlations without explicitly encouraging it to do so. Consequently, the quality of the debiasing signal is bounded by how faithfully $f_B$ captures shortcut features. In practice $f_B$ may still learn a mixture of robust and spurious features, weakening the reweighting signal---suggesting that explicitly encouraging stronger bias specialization could improve the separability between bias-aligned and bias-conflicting samples.

Other bias-agnostic approaches attempt to address bias through alternative training strategies. Just Train Twice (JTT)~\cite{jtt} proposes a two-stage training procedure in which misclassified samples from an initially trained model are upsampled during retraining, thereby implicitly increasing the importance of bias-conflicting samples. Similarly, DebiAN~\cite{debian} introduces a dual-network framework consisting of a bias discovery network and a classifier trained to adversarially remove the discovered bias signals to promote bias-invariant representations. Pastore et al.~\cite{modad} instead approach bias detection from an out-of-distribution perspective, identifying bias-conflicting samples as anomalies in the feature space of a biased model and then applying targeted upsampling and augmentation to mitigate the bias.

Collectively, these approaches demonstrate that model behavior can serve as an effective proxy for identifying dataset bias without requiring explicit supervision. However, within reweighting-based frameworks, the biased model is typically treated as a diagnostic component rather than an optimization target. The potential benefit of more explicitly encouraging stronger bias specialization in the biased model remains relatively underexplored.

Our work addresses precisely this gap. Bias Enforcement (BEN) explicitly encourages the biased model to specialize in shortcut features; by improving the quality of the bias signal produced by $f_B$, BEN strengthens reweighting-based debiasing without requiring any additional supervision.

\section{Problem Setting}
Let the data space be defined by a tuple $(x, y, b)$, where $x \in \mathcal{X}$ is an input image, $y \in \mathcal{Y}$ is the true class label, and $b \in \mathcal{B}$ is a latent bias attribute. We assume a biased training distribution $P_{train}(x, y)$ where $y$ and $b$ are spuriously correlated. A sample is considered \textbf{bias-aligned} if its attributes $(y, b)$ align with this correlation and \textbf{bias-conflicting} otherwise.

Our goal is to learn a classifier $f_D: \mathcal{X} \to \mathcal{Y}$ that minimizes the expected risk (i.e., classification error) on a target unbiased distribution $P_{test}(x, y)$, where the spurious correlation between $y$ and $b$ is removed. The primary objective is to achieve low error on this target distribution, with a particular focus on robust performance across all subgroups, especially the challenging bias-conflicting ones.

We operate under the standard \textbf{bias-agnostic} assumption, i.e., the bias attribute $b$ \textcolor{black}{label is not available} during training and testing.
\section{Proposed Approach}
\begin{figure}[t]
    \centering
    \includegraphics[width=0.58\textwidth]{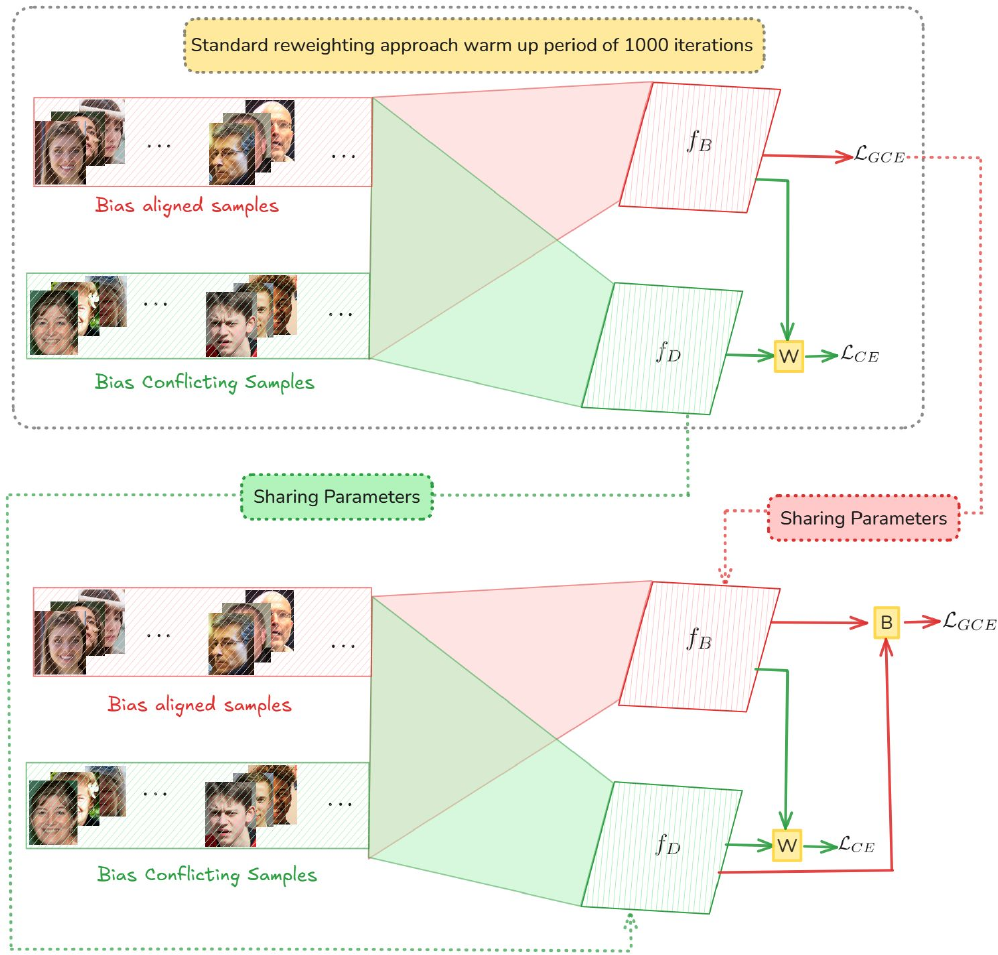}
  \caption{Overview of the Proposed Debiasing Framework with Plug-and-Play Bias Enforcement. This diagram illustrates the integration of our {Bias Enforcement} module into a standard dual-model reweighting architecture, comprising a biased model ($f_B$) and a debiased model ($f_D$). The training process begins with a {warm-up phase}, where both $f_B$ and $f_D$ are trained using a conventional reweighting strategy. During this phase, $f_B$ learns initial dataset biases (via GCE loss), and $f_D$ is guided by $f_B$'s errors. Following the warm-up period, our Bias Enforcement module is activated. This module specifically modifies the training of $f_B$ by incorporating our novel relative bias score, compelling $f_B$ to intensify its focus on bias-aligned samples. The enhanced, ``bias-enforced" $f_B$ then continues to provide signals to guide $f_D$ towards learning more robust and generalizable features. The modular design highlights the plug-and-play capability of our {Bias Enforcement} technique, allowing it to augment existing reweighting-based debiasing pipelines after an initial standard training period.}
 
\label{fig:model_architecture}

    \end{figure}
\subsection{Background}
As mentioned earlier, a prominent strategy for bias mitigation, such as the one proposed by \citep{lff}, involves a dual training setup. This means training two models, a biased model ($f_B$) and a debiased model ($f_D$), in parallel. The core idea is to train $f_D$ by leveraging the characteristics of $f_B$, often through a reweighting mechanism that emphasizes the samples that the biased model $f_B$ struggles with (i.e., bias-conflicting samples).

\subsubsection{Training $f_B$ with GCE loss}
A common approach to train the biased model $f_B$ is by using the generalized cross entropy (GCE) loss~\citep{GCE}, to make it overfit on bias aligned samples~\citep{lff}. The GCE loss encourages the model to learn easier samples first, which in our case are bias-aligned samples. The generalized cross entropy loss ($\mathcal{L}_{\text{GCE}}$) is defined as follows:
\[
\mathcal{L}_{\text{GCE}}(p_y; q) = \frac{1 - p_y^q}{q}, \quad q \in (0, 1],
\]
where $p_y$ is the predicted softmax probability for a sample with the true label as $y$, and $q$ is a hyperparameter that controls the degree of focus on confident predictions. In the limiting case, as $q \to 0$, $\mathcal{L}_{\text{GCE}}$ recovers the standard CE loss:
\[
\lim_{q \to 0} \frac{1 - p_y^q}{q} = -\log p_y.
\]
The GCE loss places greater gradient weight on correctly predicted samples (i.e., high $p_y$), as its gradient is given by:
\[
\frac{\partial \mathcal{L}_{\text{GCE}}}{\partial \theta} = p_y^q \cdot \frac{\partial \mathcal{L}_{\text{CE}}}{\partial \theta}.
\]
This formulation encourages the model to overfit on easy or high-confidence examples.

\subsubsection{Training the Debiased Model}
\label{ssubsec:training_fd}

To train the debiased model, a common approach is to employ a reweighting mechanism based on the disagreement between the biased and debiased models. The weight $W(x)$ for any training sample $x$ for the debiased model $f_D$ is defined as:
\begin{align*}
\quad W(x) = \frac{\mathrm{CE}(f_B(x), y)}{\mathrm{CE}(f_B(x), y) + \mathrm{CE}(f_D(x), y)}
\end{align*}

\noindent where, $f_B(x)$ denotes the softmax output of the biased model, $f_D(x)$ denotes the softmax output of the debiased model, $\mathrm{CE}$ is the standard cross-entropy loss. 

$W(x)$ is high when the biased model $f_B$ struggles significantly with a sample (high $CE(f_B(x),y)$) relative to the performance of the debiased model $f_D$ on the same sample. For bias aligned samples, where the biased model performs well (i.e., low loss), $W(x)$ remains low. Conversely, for bias-conflicting samples, where the biased model incurs a higher loss, the score increases, placing greater emphasis on these challenging examples during debiased model training.

\subsection{Motivation: The Value of Bias Specialization}
\label{subsec:motivation}

As discussed earlier, conventional wisdom in dual-model debiasing, such as \textit{Learning from Failure} (LfF)~\citep{lff}, utilizes a biased model ($f_B$) to identify and upweight challenging samples for a debiased model ($f_D$). While this strategy relies on the biased model as a reference signal, it does not actively optimize the \textit{quality} or \textit{purity} of that signal. Our work is driven by a counter-intuitive hypothesis: \textbf{can we achieve superior debiasing by intentionally degrading the generalization capability of the biased model?} We posit that if the biased model were to specialize exclusively on spurious correlations, it would fail more consistently on bias-conflicting samples, thereby providing a sharper, high-magnitude gradient signal to the debiased model.

To test this hypothesis, we conducted a controlled \textit{oracle experiment} on the Biased FFHQ (BFFHQ) dataset. We utilized a standard training set (0.5\% bias-conflicting samples) but evaluated on a \textbf{bias-conflicting test set}, consisting exclusively of samples where the spurious correlation does not hold. We compare a ``Standard $f_B$'' (trained normally on all data) against an ``Oracle $f_B$'' (trained exclusively on bias-aligned samples, utilizing restricted bias label information for this study only). We then use each model to guide a separate debiased model and measure the final robust accuracy.

\begin{figure}[t]
    \centering
    \begin{subfigure}[b]{0.45\textwidth}
        \centering
        \includegraphics[width=\linewidth]{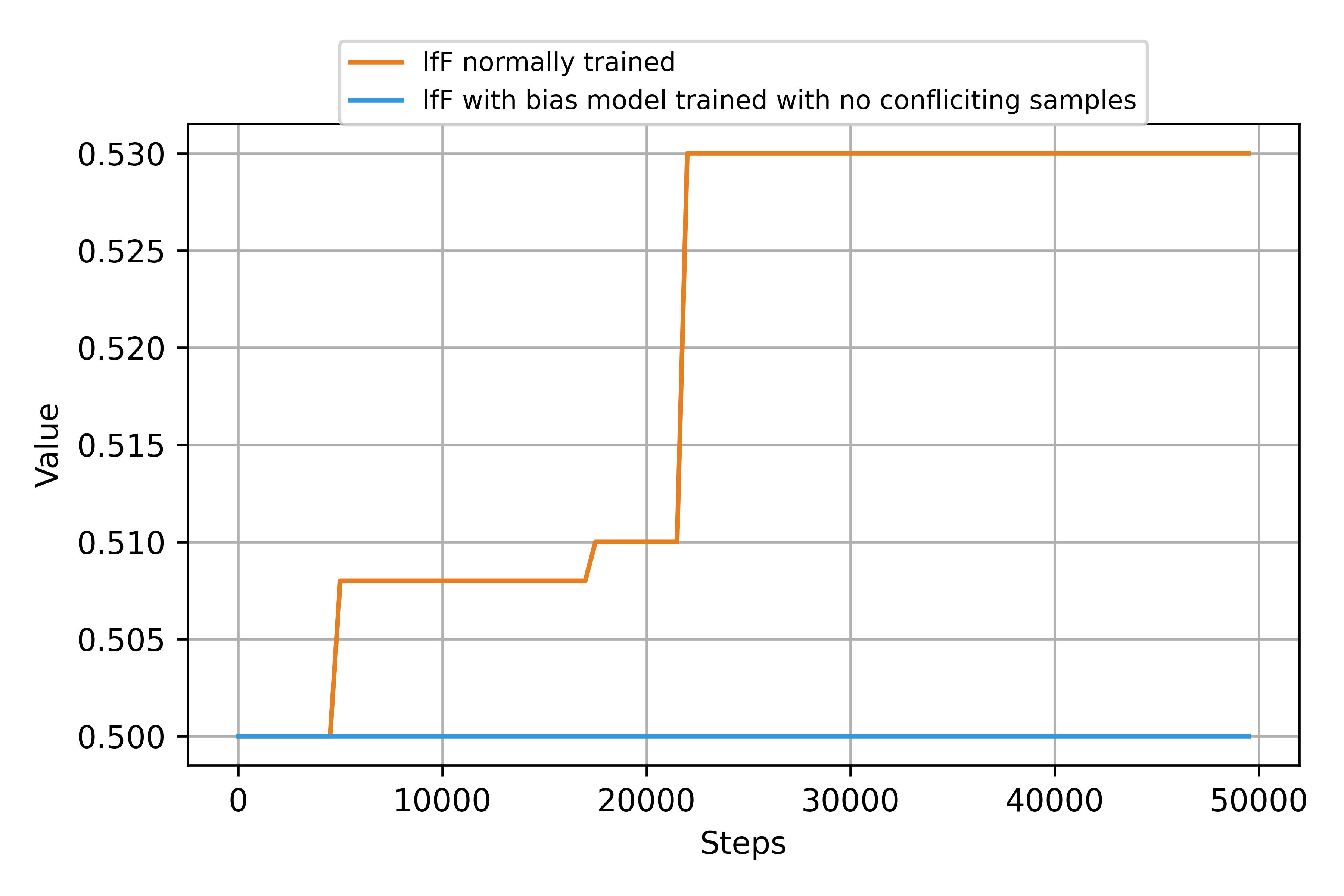}
        \caption{Biased model accuracy on conflicting test set.}
        \label{fig:fB_comparison_motivation}
    \end{subfigure}
    \hfill 
    \begin{subfigure}[b]{0.45\textwidth}
        \centering
        \includegraphics[width=\linewidth]{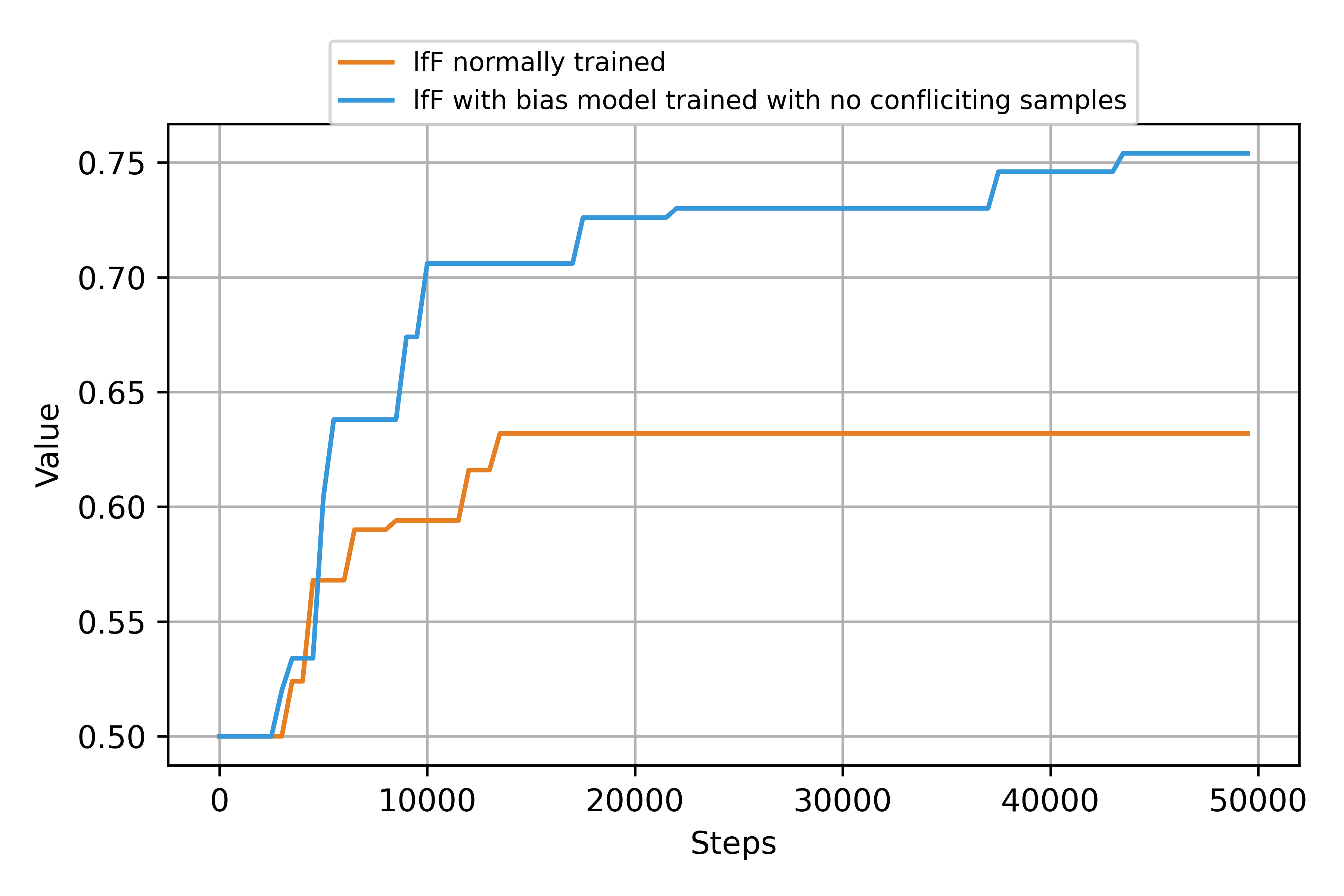}
         \caption{Debiased model accuracy on conflicting test set.}
        \label{fig:fD_comparison_motivation}
    \end{subfigure}
    \caption{\textbf{Motivational Study.} We compare a Standard LfF pipeline against an ``Oracle'' version where the biased model is forced to learn only aligned samples. (a) The Oracle $f_B$ generalizes poorly to conflicting data (50\% accuracy implies random guessing), confirming it has not learned robust features. (b) However, this ``worse'' model acts as a superior guide, boosting the final robustness of $f_D$ from 63.20\% to 75.40\%.}
    \label{fig:motivation_fig} 
\end{figure}
    
The results, presented in Figure~\ref{fig:motivation_fig}, provide a striking proof-of-concept. First, analyzing the biased models on the \textbf{conflicting test set} (Fig.~\ref{fig:fB_comparison_motivation}) reveals that the Oracle $f_B$ achieves lower accuracy ($50\%$) compared to the Standard $f_B$ ($53\%$). In this context, degradation is desirable. The Standard $f_B$'s higher accuracy implies it has inadvertently learned robust features, allowing it to generalize partially to conflicting samples. In contrast, the Oracle $f_B$'s near-random performance ($50\%$) confirms it has become a ``pure'' expert on the dataset's bias, failing completely when the spurious correlation is removed.

Crucially, this specialization has a profound downstream effect. As shown in Figure~\ref{fig:fD_comparison_motivation}, the debiased model guided by this highly specialized Oracle $f_B$ sees its accuracy on the bias-conflicting test set surge from $63.20\%$ to \textbf{$75.40\%$}, a substantial improvement. This confirms our central insight: \textbf{a biased model with poor generalization capabilities can serve as a superior guide for the debiased model.}

While this oracle experiment validates the theory, it is infeasible in practice as it requires \textit{a priori} knowledge of bias labels. This motivates our central research question: can we algorithmically \textit{emulate} this oracle effect without explicit supervision? This leads directly to our \textbf{Bias Enforcement (BEN)} strategy. Unlike ensemble methods~\citep{ensemble} that rely on explicit data pruning, BEN employs a soft, data-preserving mechanism. We utilize an adaptive reweighting scheme to dynamically steer the optimization trajectory of the biased model, effectively simulating the ``Oracle'' condition by forcing the model to prioritize bias-aligned samples purely through gradient dynamics.

\subsection{Bias Enforcement: Active Optimization of the Biased Branch}
\label{subsec:bias_enforcement_rds}

While the strategy outlined in Section~\ref{ssubsec:training_fd} focuses on debiasing the target model ($f_D$) by leveraging the errors of the biased model ($f_B$), our core proposal, \textbf{Bias Enforcement (BEN)}, fundamentally rethinks the training of $f_B$. Rather than treating the biased model as a static reference, we aim to strategically enhance its role as a ``bias expert''. The intuition is that if $f_B$ is deliberately pushed to overfit even more strongly to bias-aligned patterns, it will provide a clearer, more discriminative signal for distinguishing bias-conflicting samples, ultimately benefiting the final debiased model.

To operationalize this, we introduce a novel \textbf{Relative Bias Score (RBS)}, denoted as $B(x)$, designed specifically to modulate the training of $f_B$. This score is distinct in objective and formulation from the debiasing weight $W(x)$ used for $f_D$. The goal of $B(x)$ is to compel $f_B$ to intensify its focus on samples that satisfy the spurious correlation, particularly those where the biased model's confidence significantly outstrips the debiased model.

Consider the example of classifying birds where the background (sky) acts as a spurious cue. A standard biased model might easily classify obvious ``bird-on-sky'' samples with near-zero loss. However, nuanced bias-aligned samples, where the bird is partially obscured, or the sky texture is complex, might yield higher loss \textbf{than typical bias-aligned samples}, even for a bias-reliant model. By upweighting these samples via $B(x)$, we force $f_B$ to master even the most difficult variations of the spurious correlation, transforming it into a robust shortcut expert.

Formally, the biased model $f_B$ is trained to minimize the Generalized Cross Entropy (GCE) loss, with each sample $(x,y)$ weighted by our proposed score $B(x)$:
\begin{equation}
\label{eq:fb_update}
\theta_B \leftarrow \theta_B - \eta \nabla_{\theta_B} \sum_{(x,y) \in \mathcal{M}} B(x) \cdot \mathcal{L}_{\text{GCE}}(f_B(x), y),
\end{equation}
where $\theta_B$ represents the parameters of $f_B$, and $\mathcal{M}$ denotes the mini-batch. The Relative Bias Score $B(x)$ is computed dynamically at each iteration as:
\begin{equation}
\label{eq:w_prime}
B(x) = \frac{\mathcal{L}_{\text{CE}}(f_D(x), y)}{\mathcal{L}_{\text{CE}}(f_B(x), y) + \mathcal{L}_{\text{CE}}(f_D(x), y)}.
\end{equation}
Here, a high $B(x)$ value indicates a sample that is relatively easy for the biased model (low $\mathcal{L}_{\text{CE}}(f_B)$) but difficult for the debiased model (high $\mathcal{L}_{\text{CE}}(f_D)$). This weighting creates a feedback loop that directs $f_B$ to specialize in precisely those bias-aligned patterns that confuse $f_D$, ensuring a cleaner separation of features.

This Bias Enforcement mechanism is designed as a ``plug-and-play'' module. It empirically improves performance when integrated into various reweighting-based frameworks~\citep{lff,ensemble,hybrid}, as summarized in Algorithm~\ref{alg:ben}.

\begin{algorithm}[t]
\caption{Bias Enforcement (BEN) Training Strategy}
\label{alg:ben}
\begin{algorithmic}[1]

\REQUIRE Training set $\mathcal{D}$, learning rate $\eta$, iterations $T$, GCE parameter $q$
\ENSURE Debiased model $f_D$

\STATE \textbf{Initialize:} $\theta_B$ (biased model), $\theta_D$ (debiased model)

\FOR{$t = 1$ \TO $T$}

\STATE Sample mini-batch $\mathcal{M}=\{(x^{(b)},y^{(b)})\}_{b=1}^{B}$

\STATE \textbf{Forward pass:} compute logits $f_B(x), f_D(x)$ for $x\in\mathcal{M}$

\STATE \textbf{Step 1: Sample weighting}

\FOR{each $(x,y)\in\mathcal{M}$}

\STATE Debiasing weight:
\STATE \quad $W(x)=
\frac{\mathcal{L}_{\text{CE}}(f_B(x),y)}
{\mathcal{L}_{\text{CE}}(f_B(x),y)+\mathcal{L}_{\text{CE}}(f_D(x),y)}$

\STATE Relative bias score:
\STATE \quad $B(x)=
\frac{\mathcal{L}_{\text{CE}}(f_D(x),y)}
{\mathcal{L}_{\text{CE}}(f_B(x),y)+\mathcal{L}_{\text{CE}}(f_D(x),y)}$

\ENDFOR

\STATE \textbf{Step 2: BEN update}

\STATE \quad $\theta_B \leftarrow \theta_B-\eta\nabla_{\theta_B}
\sum_{(x,y)\in\mathcal{M}}
B(x)\,\mathcal{L}_{\text{GCE}}(f_B(x),y;q)$

\STATE \textbf{Step 3: Debiased model update}

\STATE \quad $\theta_D \leftarrow \theta_D-\eta\nabla_{\theta_D}
\sum_{(x,y)\in\mathcal{M}}
W(x)\,\mathcal{L}_{\text{CE}}(f_D(x),y)$

\ENDFOR

\STATE \textbf{Return:} $f_D$

\end{algorithmic}
\end{algorithm}

\subsection{Datasets}
    We evaluate our method on three standard benchmarks extensively used in the bias mitigation literature. For all datasets, we follow the evaluation protocols described below: 
\begin{enumerate}
    \item \textbf{Colored MNIST (CMNIST)}~\citep{lff}: A modified version of MNIST\citep{1571417126193283840} where color acts as a confounding variable. We evaluate models trained on bias ratios of $0.5\%$, $1.0\%$, $2.0\%$, and $5.0\%$ to test robustness under varying degrees of skew. The test set is balanced and consists of both aligned samples, where digit color match their training color priors, and conflicting samples, where digit color is different from their training priors.
    
    \item \textbf{Biased FFHQ (BFFHQ)}~\citep{9710845,8977347}: A face classification task utilizing \textit{age} as the target and \textit{gender} as the bias across bias ratios of $0.5\%$, $1.0\%$, $2.0\%$, and $5.0\%$ to demonstrate the stability of our method across varying difficulty levels. Following the protocol of \cite{ensemble}, the test set consists exclusively of bias-conflicting groups (Young Males and Old Females).
    
    \item \textbf{Dogs vs. Cats}~\citep{kim2019learning, dogs-vs-cats}: A binary classification task where fur color correlates with the species. We evaluate models trained on bias ratios of $1.0\%$ and $5.0\%$. The standard test set available consists of only conflicting samples, where the color-label correlations are reversed compared to the training set.
\end{enumerate}

\subsection{Implementation Details}
\label{sec:implementation_details}

\textbf{Baselines and Architecture:} To ensure a fair and direct comparison, we integrate our \textbf{Bias Enforcement (BEN)} module directly into the official codebases of three state-of-the-art baselines: \textbf{LfF}~\citep{lff}, \textbf{BiasEnsemble}~\citep{ensemble}, and \textbf{HSSBD}~\citep{hybrid}. We strictly adhere to the backbone architectures used in the original works to ensure that performance gains are attributable solely to our optimization strategy. Specifically, we employ a \textbf{ResNet-18}~\citep{7780459} for BFFHQ and Dogs vs. Cats, and a standard Multi-Layer Perceptron (MLP) with three hidden layers for Colored MNIST.

\textbf{Hyperparameters:} To demonstrate the ``plug-and-play'' capability of BEN, we retain all original hyperparameters from the baseline methods, including learning rates, batch sizes, and optimizer choices (typically Adam). All models are trained for $50,000$ iterations.

\textbf{Module Configuration:} As outlined in our framework, BEN is activated after a brief warm-up period (e.g., $1,000$ iterations) to allow the biased model to form an initial representation. To prevent numerical instability we introduce a clipping threshold $\alpha$ for the Relative Bias Score, ensuring $B(x) \geq \alpha$. All experiments were conducted on a single NVIDIA RTX A5000 GPU.

\begin{table}[t]
\centering
\caption{\textbf{Colored MNIST:} Unified performance analysis. \textbf{Con.}: Conflicting Accuracy (Robustness); \textbf{Ovr.}: Overall Accuracy. Columns \textbf{Lbl} and \textbf{Typ} indicate whether a method requires \textit{Bias Labels} and a pre-defined \textit{Bias Type} during training. The \textcolor{gaincolor}{\textbf{green annotations}} denote absolute improvements over the corresponding baseline. Methods marked with * are reported directly from \citep{ensemble}; for these baselines only conflicting accuracy is available.}
\renewcommand{\arraystretch}{1.2} 
\setlength{\tabcolsep}{3pt}
\resizebox{\textwidth}{!}{%
\begin{tabular}{l cc | cc | cc | cc | cc}
\toprule
& & & \multicolumn{2}{c}{\textbf{0.5\%}} & \multicolumn{2}{c}{\textbf{1.0\%}} & \multicolumn{2}{c}{\textbf{2.0\%}} & \multicolumn{2}{c}{\textbf{5.0\%}} \\
\cmidrule(lr){4-5} \cmidrule(lr){6-7} \cmidrule(lr){8-9} \cmidrule(lr){10-11}
\textbf{Method} & \textbf{Lbl} & \textbf{Typ} & \textbf{Con.} & \textbf{Ovr.} & \textbf{Con.} & \textbf{Ovr.} & \textbf{Con.} & \textbf{Ovr.} & \textbf{Con.} & \textbf{Ovr.} \\ \midrule

LNL*~\citep{kim2019learning} & \cmark & \cmark & 36.29 & - & 49.48 & - & 63.30 & - & 81.30 & - \\
EnD*~\citep{tartaglione2021end} & \cmark & \cmark & 35.33 & - & 48.97 & - & 67.01 & - & 82.09 & - \\
ReBias*~\citep{bahng2020rebias} & \xmark & \cmark & 60.86 & - & \textbf{82.78} & - & \textbf{92.00} & - & \textbf{96.45} & - \\ 
MLP (ERM) & \xmark & \xmark & 26.98 & 34.33 & 50.18 & 55.18 & 63.66 & 67.26 & 81.55 & 83.38 \\
LfF~\citep{lff} & \xmark & \xmark & 59.62 & 60.89 & 73.89 & 75.68 & 83.99 & 84.85 & 90.47 & 90.88 \\
BiasEns~\citep{ensemble} & \xmark & \xmark & 69.19 & 70.17 & 79.74 & 80.04 & 85.78 & 86.00 & 90.00 & 89.89 \\
HSSbD~\citep{hybrid} & \xmark & \xmark & 66.24 & 67.06 & 70.09 & 70.75 & 83.52 & 84.23 & 89.49 & 89.63 \\ 
MoDAD~\citep{modad} & \xmark & \xmark & 47.64 & 52.85 & 65.81 & 69.15 & 67.01 & 69.90 & 82.11 & 83.86 \\

\midrule
\rowcolor{rowgray} \textbf{+ BEN (w/ LfF)} & \xmark & \xmark & 
\val{67.11}{7.49} & \val{68.23}{7.34} & \val{78.57}{4.68} & \val{79.05}{3.37} & \val{84.57}{0.58} & \val{85.37}{0.52} & \val{91.11}{0.64} & \val{91.65}{0.77} \\

\rowcolor{rowgray} \textbf{+ BEN (w/ BiasEns)} & \xmark & \xmark & 
\val{71.63}{2.44} & \val{73.22}{3.05} & \val{80.30}{0.56} & \val{80.94}{0.90} & \val{86.28}{0.50} & \val{86.51}{0.51} & \val{90.40}{0.40} & \val{90.40}{0.51} \\

\rowcolor{rowgray} \textbf{+ BEN (w/ HSSbD)} & \xmark & \xmark & 
\val{67.49}{1.25} & \val{67.53}{0.47} & \val{80.36}{10.27} & \val{80.70}{9.95} & \val{84.86}{1.34} & \val{85.17}{0.94} & \val{90.62}{1.13} & \val{91.08}{1.45} \\ 
\bottomrule
\end{tabular}%
}
\label{tab:cmnist_unified}
\end{table}
\begin{table}[t]
\centering
\caption{\textbf{Biased FFHQ:} Unified performance analysis. \textbf{Con.}: Conflicting Accuracy (Robustness); \textbf{Ovr.}: Overall Accuracy. Columns \textbf{Lbl} and \textbf{Typ} indicate whether a method requires \textit{Bias Labels} \textbf{and} a pre-defined \textit{Bias Type} during training. The \textcolor{gaincolor}{\textbf{green annotations}} denote absolute improvements over the corresponding baseline. Methods marked with * are reported directly from \citep{ensemble}; for these baselines, only conflicting accuracy is available. \textit{Note: Following the protocol of \citep{ensemble}, the test set for this dataset consists solely of bias-conflicting samples, the `Overall' accuracy reported here is identical to the `Conflicting' accuracy.}}
\renewcommand{\arraystretch}{1.2} 
\setlength{\tabcolsep}{3pt}
\resizebox{\textwidth}{!}{%
\begin{tabular}{l cc | cc | cc | cc | cc}
\toprule
& & & \multicolumn{2}{c}{\textbf{0.5\%}} & \multicolumn{2}{c}{\textbf{1.0\%}} & \multicolumn{2}{c}{\textbf{2.0\%}} & \multicolumn{2}{c}{\textbf{5.0\%}} \\
\cmidrule(lr){4-5} \cmidrule(lr){6-7} \cmidrule(lr){8-9} \cmidrule(lr){10-11}
\textbf{Method} & \textbf{Lbl} & \textbf{Typ} & \textbf{Con.} & \textbf{Ovr.} & \textbf{Con.} & \textbf{Ovr.} & \textbf{Con.} & \textbf{Ovr.} & \textbf{Con.} & \textbf{Ovr.} \\ \midrule

LNL*~\citep{kim2019learning} & \cmark & \cmark & 56.88 & 56.88 & 62.64 & 62.64 & 69.80 & 69.80 & 83.08 & 83.08 \\
EnD*~\citep{tartaglione2021end} & \cmark & \cmark & 55.96 & 55.96 & 60.88 & 60.88 & 69.72 & 69.72 & 82.88 & 82.88 \\
ReBias*~\citep{bahng2020rebias} & \xmark & \cmark & 55.76 & 55.76 & 60.68 & 60.68 & 69.60 & 69.60 & 82.64 & 82.64 \\ 
ResNet (ERM) & \xmark & \xmark & 51.60 & 51.60 & 58.20 & 58.20 & 64.80 & 64.80 & 82.00 & 82.00 \\
LfF~\citep{lff} & \xmark & \xmark & 63.20 & 63.20 & 66.60 & 66.60 & 71.20 & 71.20 & 81.20 & 81.20 \\
BiasEns~\citep{ensemble} & \xmark & \xmark & 65.00 & 65.00 & 70.00 & 70.00 & 79.00 & 79.00 & 87.20 & 87.20 \\
HSSbD~\citep{hybrid} & \xmark & \xmark & 62.40 & 62.40 & 63.80 & 63.80 & 69.60 & 69.60 & 74.20 & 74.20 \\ 
MoDAD~\citep{modad} & \xmark & \xmark & 63.80 & 63.80 & 66.40 & 66.40 & 64.20 & 64.20 & 68.00 & 68.00 \\ 

\midrule
\rowcolor{rowgray} \textbf{+ BEN (w/ LfF)} & \xmark & \xmark & 
\val{69.50}{6.30} & \val{69.50}{6.30} & \val{68.80}{2.20} & \val{68.80}{2.20} & \val{74.20}{3.00} & \val{74.20}{3.00} & \val{84.00}{2.80} & \val{84.00}{2.80} \\

\rowcolor{rowgray} \textbf{+ BEN (w/ BiasEns)} & \xmark & \xmark & 
\val{70.40}{5.40} & \val{70.40}{5.40} & \val{73.80}{3.80} & \val{73.80}{3.80} & \val{79.60}{0.60} & \val{79.60}{0.60} & \val{89.00}{1.80} & \val{89.00}{1.80} \\

\rowcolor{rowgray} \textbf{+ BEN (w/ HSSbD)} & \xmark & \xmark & 
\val{65.00}{2.60} & \val{65.00}{2.60} & \val{68.80}{5.00} & \val{68.80}{5.00} & \val{74.40}{4.80} & \val{74.40}{4.80} & \val{83.20}{9.00} & \val{83.20}{9.00} \\ 
\bottomrule
\end{tabular}%
}
\label{tab:bffhq_unified}
\end{table}
\begin{table}[t]
\centering
\caption{\textbf{Dogs vs. Cats:} Unified performance analysis. \textbf{Con.}: Conflicting Accuracy (Robustness); \textbf{Ovr.}: Overall Accuracy. Columns \textbf{Lbl} and \textbf{Typ} indicate whether a method requires \textit{Bias Labels} \textbf{and} a pre-defined \textit{Bias Type} during training. The \textcolor{gaincolor}{\textbf{green annotations}} denote absolute improvements. Methods marked with * are reported directly from \citep{ensemble}. \textit{Note: Since the standard test set for this dataset consists solely of bias-conflicting samples, the `Overall' accuracy reported here is identical to the `Conflicting' accuracy.}}
\renewcommand{\arraystretch}{1.2} 
\setlength{\tabcolsep}{6pt} 
\resizebox{\textwidth}{!}{%
\begin{tabular}{l cc | cc | cc }
\toprule
& & & \multicolumn{2}{c}{\textbf{1.0\%}} & \multicolumn{2}{c}{\textbf{5.0\%}} \\
\cmidrule(lr){4-5} \cmidrule(lr){6-7}
\textbf{Method} & \textbf{Lbl} & \textbf{Typ} & \textbf{Con.} & \textbf{Ovr.} & \textbf{Con.} & \textbf{Ovr.} \\ \midrule

LNL*~\citep{kim2019learning} & \cmark & \cmark & 50.90 & 50.90 & 73.96 & 73.96 \\
EnD*~\citep{tartaglione2021end} & \cmark & \cmark & 48.56 & 48.56 & 68.24 & 68.24 \\
ReBias*~\citep{bahng2020rebias} & \xmark & \cmark & 48.70 & 48.70 & 65.74 & 65.74 \\ 
ResNet (ERM) & \xmark & \xmark & 31.50 & 31.50 & 63.30 & 63.30 \\
LfF~\citep{lff} & \xmark & \xmark & 75.20 & 75.20 & 81.70 & 81.70 \\
BiasEns~\citep{ensemble} & \xmark & \xmark & 75.10 & 75.10 & 87.20 & 87.20 \\
HSSbD~\citep{hybrid} & \xmark & \xmark & 76.70 & 76.70 & 92.10 & 92.10 \\ 

\midrule
\rowcolor{rowgray} \textbf{+ BEN (w/ LfF)} & \xmark & \xmark & 
\val{77.20}{2.00} & \val{77.20}{2.00} & \val{87.00}{5.30} & \val{87.00}{5.30} \\

\rowcolor{rowgray} \textbf{+ BEN (w/ BiasEns)} & \xmark & \xmark & 
\val{77.10}{2.00} & \val{77.10}{2.00} & \val{87.71}{0.51} & \val{87.71}{0.51} \\

\rowcolor{rowgray} \textbf{+ BEN (w/ HSSbD)} & \xmark & \xmark & 
\val{80.20}{3.50} & \val{80.20}{3.50} & \val{92.63}{0.53} & \val{92.63}{0.53} \\ 
\bottomrule
\end{tabular}%
}
\label{tab:dogscats_unified}
\end{table}
\subsection{Results and Analysis}
\label{main_results}

We present a comprehensive quantitative evaluation of our \textbf{Bias Enforcement (BEN)} module on three benchmark datasets. Detailed comparisons are provided in Tables~\ref{tab:cmnist_unified}, \ref{tab:bffhq_unified}, and \ref{tab:dogscats_unified}. The experiments validate the efficacy and ``plug-and-play'' nature of our approach, demonstrating consistent performance improvements when integrated into established debiasing methods.

\subsubsection{Colored MNIST}
The results on Colored MNIST (Table~\ref{tab:cmnist_unified}) highlight the efficacy of our method in highly biased regimes. In the most challenging setting ($0.5\%$ conflicting samples), BEN boosts the accuracy of all baselines, most notably improving LfF by a substantial \textbf{+7.49\%} and BiasEnsemble by \textbf{+3.05\%}. The strongest gain is observed with HSSbD at the $1.0\%$ level, where performance increases by \textbf{+10.27\%}.

This performance underscores the fundamental mechanism of Bias Enforcement: by forcing the biased model ($f_B$) to prioritize the simple color-label correlation, it generates a high-magnitude error signal on the few available conflicting samples, effectively flagging them for the debiased model ($f_D$). As the bias becomes less extreme (e.g., at $5.0\%$), the relative gains become more modest (e.g., $+0.51\%$). This is expected, as baselines like BiasEnsemble are already highly effective when sufficient conflicting data exists, leaving a smaller margin for improvement. However, BEN still provides a consistent additive boost, confirming its stability. Even though in terms of performance ReBias is superior in this case, but it requires predefined bias types as compared re-weighting based approaches which do not require an knowledge of bias.

\subsubsection{Biased FFHQ}
On the complex, real-world biases of BFFHQ (Table~\ref{tab:bffhq_unified}), BEN demonstrates robust applicability across all bias levels. In the high-bias $0.5\%$ setting, it delivers significant gains of \textbf{+6.30\%} for LfF and \textbf{+5.40\%} for BiasEnsemble. Notably, it provides a \textbf{+9.00\%} improvement to the strong HSSbD baseline at the $5.0\%$ level.

This result is particularly significant because facial attributes (age vs. gender) are more semantically entangled than simple color cues. The results suggest that BEN effectively amplifies $f_B$'s sensitivity to these nuanced spurious correlations, enabling $f_D$ to better disentangle the latent causal features. It is also worth noting that while a standard ResNet (ERM) achieves a competitive $82.00\%$ at the $5.0\%$ level, integrating BEN elevates specialized methods well beyond this baseline (up to $89.00\%$), demonstrating the value of explicit bias mitigation even when the dataset is not severely skewed.

\subsubsection{Dogs and Cats}
Table~\ref{tab:dogscats_unified} presents results on the Dogs \& Cats dataset. Here, BEN provides a critical boost to the LfF baseline, improving it by \textbf{+5.30\%} at the $5.0\%$ level. More importantly, it pushes the highly competitive HSSbD baseline from $76.70\%$ to \textbf{80.20\%} in the challenging $1.0\%$ regime.

These consistent gains confirm that Bias Enforcement can successfully intensify the biased model's focus on salient texture/color correlations, providing a cleaner learning signal. While gains on the already high-performing models at $5.0\%$ are modest (e.g., $+0.53\%$), the improvement remains positive, indicating that BEN does not degrade performance even when the baseline is near saturation.

\begin{figure}[t] 
\centering
\includegraphics[width=0.95\columnwidth]{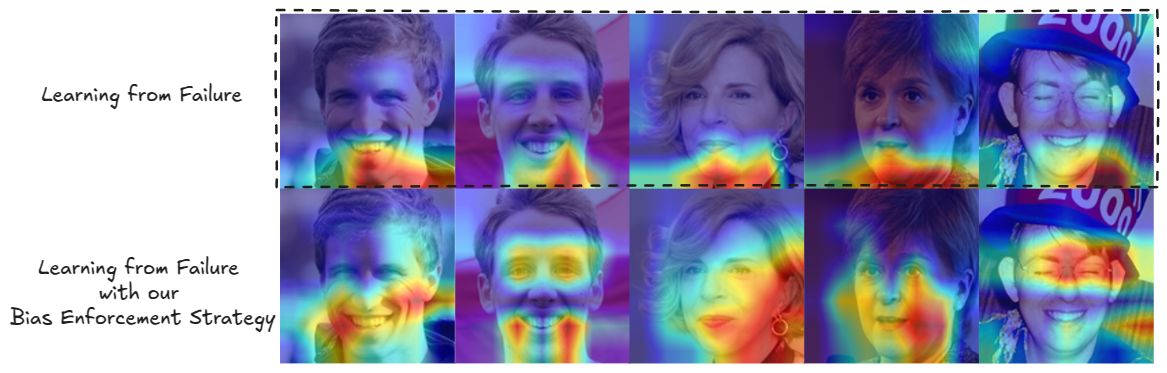}
\caption{\textbf{Visualizing Robustness (LfF vs. LfF + BEN) on BFFHQ.} Grad-CAM visualizations on bias-conflicting faces. While the baseline LfF model (top) often relies on peripheral gender cues (e.g., hair), the BEN-augmented model (bottom) shifts focus to central facial features relevant to aging (e.g., skin texture), confirming better disentanglement of age from gender.}
\label{fig:lff_cam}
\end{figure}

\begin{figure}[t] 
\centering
\includegraphics[width=0.95\columnwidth]{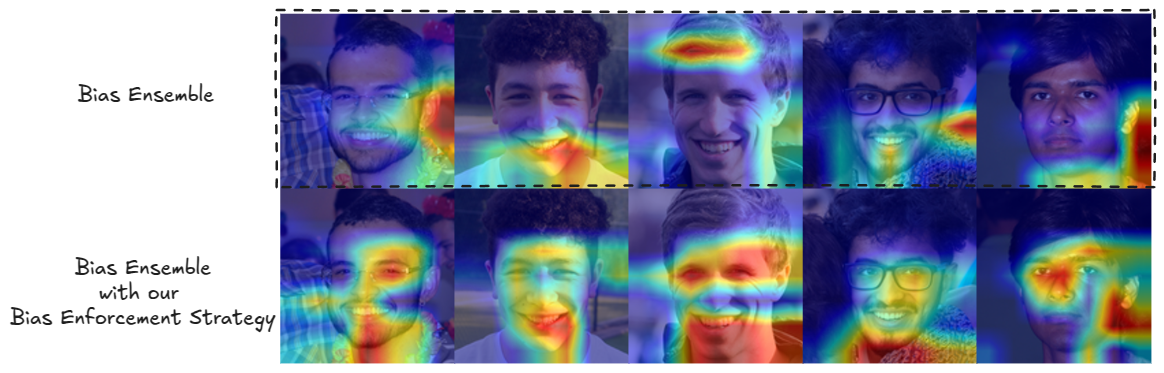}
\caption{\textbf{Impact on BiasEnsemble.} Even with a strong baseline, our method (bottom) produces cleaner attention maps that focus more distinctly on facial structure rather than confounding gender attributes compared to the baseline (top).}
\label{fig:biasens_cam}
\end{figure}

\begin{figure}[t] 
\centering
\includegraphics[width=0.95\columnwidth]{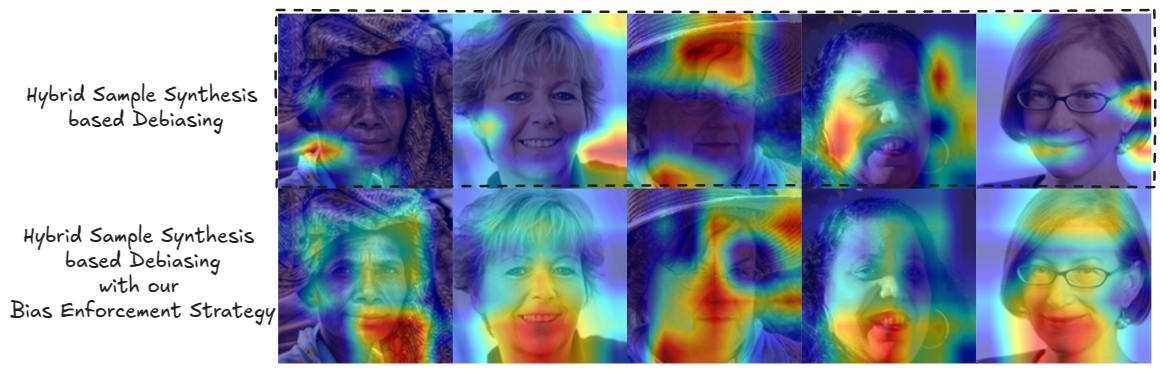}
\caption{\textbf{Impact on HSSbD.} The BEN-augmented model (bottom) demonstrates superior focus on fine-grained age-related details compared to the original HSSbD framework (top).}
\label{fig:hssbd_cam}
\end{figure}
\begin{figure}[h]
    \centering
    \begin{subfigure}[b]{0.48\textwidth}
        \centering
        \includegraphics[width=\linewidth]{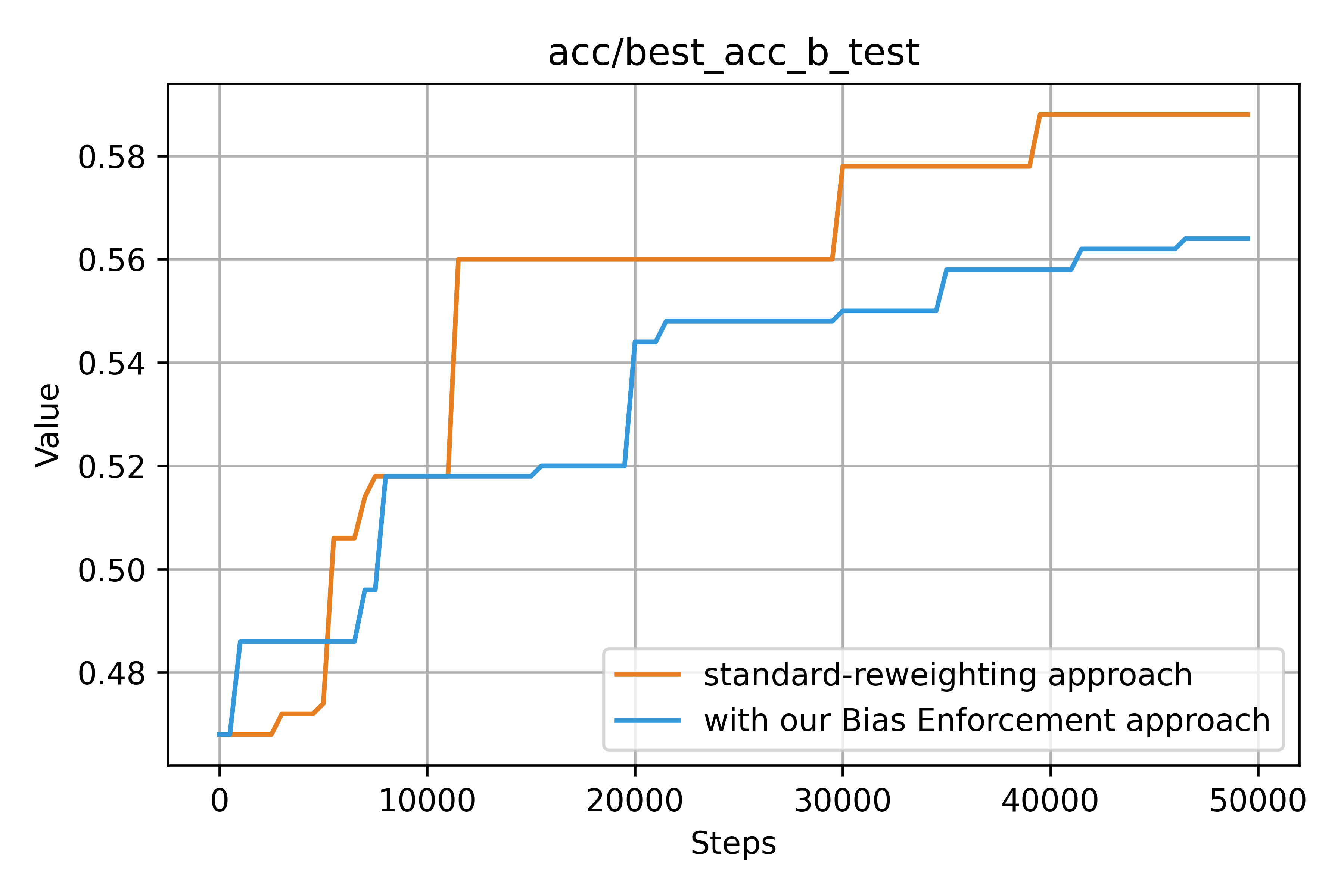}
        \caption{Biased Model ($f_B$) on Conflicting Test Set}
        \label{fig:hssbd_fb_test_acc}
    \end{subfigure}
    \hfill
    \begin{subfigure}[b]{0.48\textwidth}
        \centering
        \includegraphics[width=\linewidth]{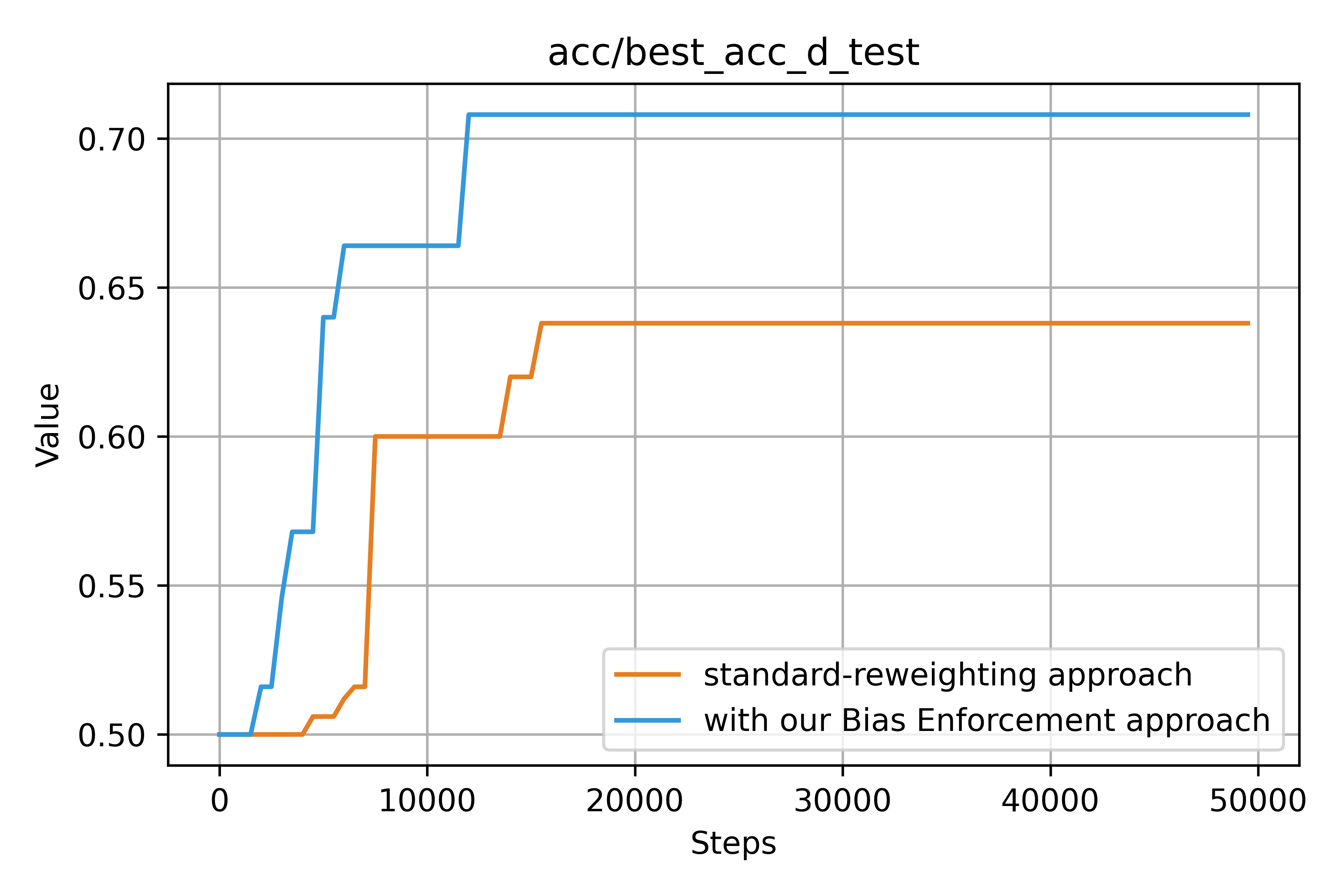}
        \caption{Debiased Model ($f_D$) on Conflicting Test Set}
        \label{fig:hssbd_fd_test_acc}
    \end{subfigure}
    \caption{\textbf{Training Dynamics on Biased FFHQ.} (a) The BEN-trained biased model (Orange) exhibits lower accuracy on the conflicting test set compared to the baseline (Blue), confirming it has become a ``pure'' shortcut expert that fails when the bias is removed. (b) Consequently, the debiased model guided by this expert achieves consistently higher robust accuracy.}
    \label{fig:hssbd_accuracy_curves}
\end{figure}

\begin{table}[t]
\centering
\caption{\textbf{Ablation on CMNIST:} Validation accuracy (\%) and \textcolor{gaincolor}{(\footnotesize improvement)} over baselines. The selected $\alpha$ values are in \textbf{bold}.}
\setlength{\tabcolsep}{3pt}
\renewcommand{\arraystretch}{1.1}
\resizebox{\columnwidth}{!}{%
\begin{tabular}{l|c|cccc|c}
\toprule
\textbf{Method} & $\alpha$ & \textbf{0.5\%} & \textbf{1.0\%} & \textbf{2.0\%} & \textbf{5.0\%} & \textbf{Avg $\Delta$} \\ \midrule
\textit{Baselines} & - & 60.39 & 75.14 & 84.36 & 90.37 & - \\ \midrule
\multirow{5}{*}{+ BEN (Ours)} & 0.5 & 66.87 \textcolor{gaincolor}{\footnotesize (+6.48)} & 74.99 {\footnotesize (-0.15)} & 85.61 \textcolor{gaincolor}{\footnotesize (+1.25)} & 90.08 \textcolor{black}{\footnotesize (-0.29)} & +1.82 \\
(on LfF) & \textbf{0.6} & \textbf{67.72} \textcolor{gaincolor}{\footnotesize (+7.33)} & \textbf{78.51} \textcolor{gaincolor}{\footnotesize (+3.37)} & \textbf{84.88} \textcolor{gaincolor}{\footnotesize (+0.52)} & \textbf{90.87} \textcolor{gaincolor}{\footnotesize (+0.50)} & \textbf{+2.93} \\
 & 0.7 & 59.94 \textcolor{black}{\footnotesize (-0.45)} & 79.94 \textcolor{gaincolor}{\footnotesize (+4.80)} & 83.89 \textcolor{black}{\footnotesize (-0.47)} & 90.12 \textcolor{black}{\footnotesize (-0.25)} & +0.91 \\
 & 0.8 & 68.84 \textcolor{gaincolor}{\footnotesize (+8.45)} & 76.55 \textcolor{gaincolor}{\footnotesize (+1.41)} & 83.37 \textcolor{black}{\footnotesize (-0.99)} & 90.02 \textcolor{black}{\footnotesize (-0.35)} & +2.13 \\
 & 0.9 & 62.33 \textcolor{gaincolor}{\footnotesize (+1.94)} & 78.42 \textcolor{gaincolor}{\footnotesize (+3.28)} & 85.25 \textcolor{gaincolor}{\footnotesize (+0.89)} & 89.98 \textcolor{black}{\footnotesize (-0.39)} & +1.43 \\ \midrule
\textit{Baselines} & - & 69.68 & 79.89 & 85.46 & 89.39 & - \\ \midrule
\multirow{5}{*}{+ BEN (Ours)} & \textbf{0.5} & \textbf{72.74} \textcolor{gaincolor}{\footnotesize (+3.06)} & \textbf{80.44} \textcolor{gaincolor}{\footnotesize (+0.55)} & \textbf{85.97} \textcolor{gaincolor}{\footnotesize (+0.51)} & \textbf{89.89} \textcolor{gaincolor}{\footnotesize (+0.50)} & \textbf{+1.15} \\
(on BiasEns) & 0.6 & 70.81 \textcolor{gaincolor}{\footnotesize (+1.13)} & 78.62 \textcolor{black}{\footnotesize (-1.27)} & 85.68 \textcolor{gaincolor}{\footnotesize (+0.22)} & 89.76 \textcolor{gaincolor}{\footnotesize (+0.37)} & +0.11 \\
 & 0.7 & 70.00 \textcolor{gaincolor}{\footnotesize (+0.32)} & 78.64 \textcolor{black}{\footnotesize (-1.25)} & 85.29 \textcolor{black}{\footnotesize (-0.17)} & 89.62 \textcolor{gaincolor}{\footnotesize (+0.23)} & -0.22 \\
 & 0.8 & 72.45 \textcolor{gaincolor}{\footnotesize (+2.77)} & 81.57 \textcolor{gaincolor}{\footnotesize (+1.68)} & 85.03 \textcolor{black}{\footnotesize (-0.43)} & 88.80 \textcolor{black}{\footnotesize (-0.59)} & +0.86 \\
 & 0.9 & 71.36 \textcolor{gaincolor}{\footnotesize (+1.68)} & 81.57 \textcolor{gaincolor}{\footnotesize (+1.68)} & 85.03 \textcolor{black}{\footnotesize (-0.43)} & 88.80 \textcolor{black}{\footnotesize (-0.59)} & +0.59 \\ \midrule
\textit{Baselines} & - & 66.54 & 70.28 & 83.68 & 89.10 & - \\ \midrule
\multirow{5}{*}{+ BEN (Ours)} & 0.5 & 69.64 \textcolor{gaincolor}{\footnotesize (+3.10)} & 78.61 \textcolor{gaincolor}{\footnotesize (+8.33)} & 84.53 \textcolor{gaincolor}{\footnotesize (+0.85)} & 90.01 \textcolor{gaincolor}{\footnotesize (+0.91)} & +3.30 \\
(on HSSbD) & \textbf{0.6} & \textbf{67.74} \textcolor{gaincolor}{\footnotesize (+1.20)} & \textbf{80.23} \textcolor{gaincolor}{\footnotesize (+9.95)} & \textbf{84.63} \textcolor{gaincolor}{\footnotesize (+0.95)} & \textbf{90.55} \textcolor{gaincolor}{\footnotesize (+1.45)} & \textbf{+3.39} \\
 & 0.7 & 64.41 \textcolor{black}{\footnotesize (-2.13)} & 80.62 \textcolor{gaincolor}{\footnotesize (+10.34)} & 83.85 \textcolor{gaincolor}{\footnotesize (+0.17)} & 90.76 \textcolor{gaincolor}{\footnotesize (+1.66)} & +2.51 \\
 & 0.8 & 67.07 \textcolor{gaincolor}{\footnotesize (+0.53)} & 73.00 \textcolor{gaincolor}{\footnotesize (+2.72)} & 84.90 \textcolor{gaincolor}{\footnotesize (+1.22)} & 90.73 \textcolor{gaincolor}{\footnotesize (+1.63)} & +1.53 \\
 & 0.9 & 62.89 \textcolor{black}{\footnotesize (-3.65)} & 73.50 \textcolor{gaincolor}{\footnotesize (+3.22)} & 79.06 \textcolor{black}{\footnotesize (-4.62)} & 87.81 \textcolor{black}{\footnotesize (-1.29)} & -1.59 \\ \bottomrule
\end{tabular}%
}
\label{table:Ablation1}
\end{table}

\begin{table}[t]
\centering
\caption{\textbf{Ablation on Biased FFHQ:} Validation accuracy (\%) and \textcolor{gaincolor}{(\footnotesize improvement)} over baselines.}
\setlength{\tabcolsep}{3pt}
\renewcommand{\arraystretch}{1.1}
\resizebox{\columnwidth}{!}{%
\begin{tabular}{l|c|cccc|c}
\toprule
\textbf{Method} & $\alpha$ & \textbf{0.5\%} & \textbf{1.0\%} & \textbf{2.0\%} & \textbf{5.0\%} & \textbf{Avg $\Delta$} \\ \midrule
\textit{Baselines} & - & 62.69 & 66.06 & 70.72 & 80.70 & - \\ \midrule
\multirow{5}{*}{+ BEN (Ours)} & \textbf{0.5} & \textbf{68.99} \textcolor{gaincolor}{\footnotesize (+6.30)} & \textbf{68.26} \textcolor{gaincolor}{\footnotesize (+2.20)} & \textbf{73.72} \textcolor{gaincolor}{\footnotesize (+3.00)} & \textbf{83.50} \textcolor{gaincolor}{\footnotesize (+2.80)} & \textbf{+3.58} \\
(on LfF) & 0.6 & 66.09 \textcolor{gaincolor}{\footnotesize (+3.40)} & 66.86 \textcolor{gaincolor}{\footnotesize (+0.80)} & 72.92 \textcolor{gaincolor}{\footnotesize (+2.20)} & 82.70 \textcolor{gaincolor}{\footnotesize (+2.00)} & +2.10 \\
 & 0.7 & 64.89 \textcolor{gaincolor}{\footnotesize (+2.20)} & 70.46 \textcolor{gaincolor}{\footnotesize (+4.40)} & 72.92 \textcolor{gaincolor}{\footnotesize (+2.20)} & 80.70 \textcolor{black}{\footnotesize (0.00)} & +2.20 \\
 & 0.8 & 65.29 \textcolor{gaincolor}{\footnotesize (+2.60)} & 67.46 \textcolor{gaincolor}{\footnotesize (+1.40)} & 71.92 \textcolor{gaincolor}{\footnotesize (+1.20)} & 81.10 \textcolor{gaincolor}{\footnotesize (+0.40)} & +1.40 \\
 & 0.9 & 64.69 \textcolor{gaincolor}{\footnotesize (+2.00)} & 66.66 \textcolor{gaincolor}{\footnotesize (+0.60)} & 70.52 \textcolor{black}{\footnotesize (-0.20)} & 80.30 \textcolor{black}{\footnotesize (-0.40)} & +0.50 \\ \midrule
\textit{Baselines} & - & 64.51 & 69.49 & 78.46 & 86.72 & - \\ \midrule
\multirow{5}{*}{+ BEN (Ours)} & 0.5 & 68.31 \textcolor{gaincolor}{\footnotesize (+3.80)} & 72.29 \textcolor{gaincolor}{\footnotesize (+2.80)} & 77.46 \textcolor{black}{\footnotesize (-1.00)} & 87.72 \textcolor{gaincolor}{\footnotesize (+1.00)} & +1.65 \\
(on BiasEns) & 0.6 & 68.11 \textcolor{gaincolor}{\footnotesize (+3.60)} & 72.69 \textcolor{gaincolor}{\footnotesize (+3.20)} & 78.26 \textcolor{black}{\footnotesize (-0.20)} & 87.72 \textcolor{gaincolor}{\footnotesize (+1.00)} & +1.90 \\
 & 0.7 & 66.31 \textcolor{gaincolor}{\footnotesize (+1.80)} & 74.69 \textcolor{gaincolor}{\footnotesize (+5.20)} & 78.66 \textcolor{gaincolor}{\footnotesize (+0.20)} & 89.52 \textcolor{gaincolor}{\footnotesize (+2.80)} & +2.50 \\
 & \textbf{0.8} & \textbf{69.91} \textcolor{gaincolor}{\footnotesize (+5.40)} & \textbf{73.29} \textcolor{gaincolor}{\footnotesize (+3.80)} & \textbf{79.06} \textcolor{gaincolor}{\footnotesize (+0.60)} & \textbf{88.52} \textcolor{gaincolor}{\footnotesize (+1.80)} & \textbf{+2.90} \\
 & 0.9 & 67.31 \textcolor{gaincolor}{\footnotesize (+2.80)} & 74.69 \textcolor{gaincolor}{\footnotesize (+5.20)} & 76.26 \textcolor{black}{\footnotesize (-2.20)} & 89.72 \textcolor{gaincolor}{\footnotesize (+3.00)} & +2.20 \\ \midrule
\textit{Baselines} & - & 61.85 & 63.31 & 69.09 & 73.70 & - \\ \midrule
\multirow{5}{*}{+ BEN (Ours)} & \textbf{0.5} & \textbf{64.45} \textcolor{gaincolor}{\footnotesize (+2.60)} & \textbf{68.31} \textcolor{gaincolor}{\footnotesize (+5.00)} & \textbf{73.89} \textcolor{gaincolor}{\footnotesize (+4.80)} & \textbf{82.70} \textcolor{gaincolor}{\footnotesize (+9.00)} & \textbf{+5.85} \\
(on HSSbD) & 0.6 & 61.85 \textcolor{black}{\footnotesize (0.00)} & 70.31 \textcolor{gaincolor}{\footnotesize (+7.00)} & 71.89 \textcolor{gaincolor}{\footnotesize (+2.80)} & 78.50 \textcolor{gaincolor}{\footnotesize (+4.80)} & +3.65 \\
 & 0.7 & 62.45 \textcolor{gaincolor}{\footnotesize (+0.60)} & 70.01 \textcolor{gaincolor}{\footnotesize (+6.70)} & 71.29 \textcolor{gaincolor}{\footnotesize (+2.20)} & 77.50 \textcolor{gaincolor}{\footnotesize (+3.80)} & +3.33 \\
 & 0.8 & 59.65 \textcolor{black}{\footnotesize (-2.20)} & 65.71 \textcolor{gaincolor}{\footnotesize (+2.40)} & 69.89 \textcolor{gaincolor}{\footnotesize (+0.80)} & 81.90 \textcolor{gaincolor}{\footnotesize (+8.20)} & +2.80 \\
 & 0.9 & 61.65 \textcolor{black}{\footnotesize (-0.20)} & 66.63 \textcolor{gaincolor}{\footnotesize (+3.32)} & 70.49 \textcolor{gaincolor}{\footnotesize (+1.40)} & 76.50 \textcolor{gaincolor}{\footnotesize (+2.80)} & +1.83 \\ \bottomrule
\end{tabular}%
}
\label{table:Ablation2}
\end{table}

\begin{table}[t]
\centering
\caption{\textbf{Ablation on Dogs vs Cats:} Validation accuracy (\%) and \textcolor{gaincolor}{(\footnotesize improvement)}.}
\setlength{\tabcolsep}{8pt}
\renewcommand{\arraystretch}{1.1}
\begin{tabular}{l|c|cc|c}
\toprule
\textbf{Method} & $\alpha$ & \textbf{1.0\%} & \textbf{5.0\%} & \textbf{Avg $\Delta$} \\ \midrule
\textit{Baselines} & - & 74.70 & 81.18 & - \\ \midrule
\multirow{5}{*}{+ BEN (Ours)} & \textbf{0.5} & \textbf{76.70} \textcolor{gaincolor}{\footnotesize (+2.00)} & \textbf{86.48} \textcolor{gaincolor}{\footnotesize (+5.30)} & \textbf{+3.65} \\
(on LfF) & 0.6 & 75.80 \textcolor{gaincolor}{\footnotesize (+1.10)} & 82.88 \textcolor{gaincolor}{\footnotesize (+1.70)} & +1.40 \\
 & 0.7 & 76.80 \textcolor{gaincolor}{\footnotesize (+2.10)} & 82.48 \textcolor{gaincolor}{\footnotesize (+1.30)} & +1.70 \\
 & 0.8 & 76.50 \textcolor{gaincolor}{\footnotesize (+1.80)} & 78.38 \textcolor{black}{\footnotesize (-2.80)} & -0.50 \\
 & 0.9 & 75.50 \textcolor{gaincolor}{\footnotesize (+0.80)} & 79.48 \textcolor{black}{\footnotesize (-1.70)} & -0.45 \\ \midrule
\textit{Baselines} & - & 74.62 & 86.69 & - \\ \midrule
\multirow{5}{*}{+ BEN (Ours)} & 0.5 & 71.22 \textcolor{black}{\footnotesize (-3.40)} & 88.39 \textcolor{gaincolor}{\footnotesize (+1.70)} & -0.85 \\
(on BiasEns) & 0.6 & 74.62 \textcolor{black}{\footnotesize (0.00)} & 86.79 \textcolor{gaincolor}{\footnotesize (+0.10)} & +0.05 \\
 & 0.7 & 73.82 \textcolor{black}{\footnotesize (-0.80)} & 87.89 \textcolor{gaincolor}{\footnotesize (+1.20)} & +0.20 \\
 & \textbf{0.8} & \textbf{76.62} \textcolor{gaincolor}{\footnotesize (+2.00)} & \textbf{87.19} \textcolor{gaincolor}{\footnotesize (+0.50)} & \textbf{+1.25} \\
 & 0.9 & 75.52 \textcolor{gaincolor}{\footnotesize (+0.90)} & 88.19 \textcolor{gaincolor}{\footnotesize (+1.50)} & +1.20 \\ \midrule
\textit{Baselines} & - & 76.17 & 91.61 & - \\ \midrule
\multirow{5}{*}{+ BEN (Ours)} & 0.5 & 73.77 \textcolor{black}{\footnotesize (-2.40)} & 89.41 \textcolor{black}{\footnotesize (-2.20)} & -2.30 \\
(on HSSbD) & 0.6 & 76.27 \textcolor{gaincolor}{\footnotesize (+0.10)} & 91.01 \textcolor{black}{\footnotesize (-0.60)} & -0.25 \\
 & 0.7 & 81.67 \textcolor{gaincolor}{\footnotesize (+5.50)} & 90.01 \textcolor{black}{\footnotesize (-1.60)} & +1.95 \\
 & \textbf{0.8} & \textbf{79.67} \textcolor{gaincolor}{\footnotesize (+3.50)} & \textbf{92.12} \textcolor{gaincolor}{\footnotesize (+0.51)} & \textbf{+2.00} \\
 & 0.9 & 82.47 \textcolor{gaincolor}{\footnotesize (+6.30)} & 89.11 \textcolor{black}{\footnotesize (-2.50)} & +1.90 \\ \bottomrule
\end{tabular}%

\label{table:Ablation3}
\end{table}
\subsection{Analysis of Bias Enforcement}
\label{subsec:analysis}

The effectiveness of our \textbf{Bias Enforcement (BEN)} strategy is rooted in its ability to reshape the optimization landscape for both the biased and debiased models. To validate this mechanism beyond simple accuracy metrics, we conduct a qualitative analysis using Gradient-weighted Class Activation Mapping (Grad-CAM) to visualize the shift in feature attention.

\subsubsection{Qualitative Analysis: Visualizing Attention Shifts on BFFHQ}
We visualize the attention maps of the final debiased model ($f_D$) using Gradient-weighted Class Activation Mapping (Grad-CAM) \citep{gradcam} to determine whether the performance gains stem from genuine semantic learning.Following standard practice, we compute the gradients with respect to the last convolutional layer (specifically the final BasicBlock of \texttt{layer4} in ResNet-18), as this layer preserves the optimal balance between high-level semantic semantics and spatial resolution. In the context of BFFHQ, where \textit{gender} acts as a spurious proxy for \textit{age}, a biased model often relies on gender-specific attributes (e.g., hair length, makeup) to predict age. Conversely, a robust debiased model should focus on causally relevant age markers (e.g., skin texture, wrinkles, facial structure).

Figures~\ref{fig:lff_cam}, \ref{fig:biasens_cam}, and \ref{fig:hssbd_cam} compare the Grad-CAM visualizations of the baseline methods against their BEN-augmented counterparts on bias-conflicting samples (e.g., Young Males or Old Females).

\textbf{Shifting Focus from Gender to Age:} As observed in Figure~\ref{fig:lff_cam}, the standard LfF model (top row) often exhibits diffuse activation or focuses on peripheral features like facial hair and chin strongly correlated with gender. This indicates the model is still utilizing gender as a shortcut for age. In contrast, when BEN is applied (bottom row), the attention map shifts significantly toward the central facial regions (cheeks, eyes, mouth). This suggests that by forcing the biased teacher ($f_B$) to absorb the gender correlations, BEN compels the student ($f_D$) to learn the harder, subtle features of skin aging and structure.

\textbf{Refining Attention in Strong Baselines:} This disentanglement effect is consistent across stronger baselines as well. In the BiasEnsemble comparison (Figure~\ref{fig:biasens_cam}), the BEN-augmented model demonstrates sharper localization on age-defining facial contours, reducing reliance on gender-coded features like hairstyle. This visual evidence confirms that our ``shortcut expert'' strategy successfully forces the target model to ignore the confounding variable (gender) and scrutinize the target variable (age).

\subsubsection{Quantitative Analysis: Training Dynamics}
Beyond visualizations, we analyze the training dynamics to verify that BEN operates according to our theoretical hypothesis. We use the HSSbD framework on the Biased FFHQ dataset as a representative case study, plotting the accuracy curves on the \textbf{bias-conflicting test set} in Figure~\ref{fig:hssbd_accuracy_curves}.

\textbf{Specialization of the Biased Model:} Figure~\ref{fig:hssbd_fb_test_acc} illustrates the test accuracy of the biased model ($f_B$). A striking divergence is observed: the $f_B$ trained with BEN (orange curve) achieves significantly \textit{lower} accuracy than the baseline $f_B$ (blue curve). On a bias-conflicting test set, this degradation is a positive indicator of success. It confirms that BEN has successfully suppressed the learning of robust features, forcing $f_B$ to rely almost exclusively on spurious correlations (which fail on this test set). The baseline $f_B$, by contrast, inadvertently learns some robust features, leading to higher conflicting accuracy but a noisier debiasing signal.

\textbf{Robustness of the Debiased Model:} This suppression of robust features in $f_B$ directly translates to gains in the target model. As shown in Figure~\ref{fig:hssbd_fd_test_acc}, the debiased model ($f_D$) guided by BEN achieves a higher and more stable peak accuracy compared to the baseline. By receiving a sharper, high-magnitude error signal from the specialized $f_B$, the target model is effectively ``immunized" against the bias, allowing it to generalize better to the challenging conflicting samples.

\subsection{Ablation Study: Sensitivity to Hyperparameter $\alpha$}
\label{subsec:ablation}

Our \textbf{Bias Enforcement} module introduces a single hyperparameter, $\alpha$, which acts as a lower bound for the Relative Bias Score (RBS) to stabilize training (see Section~\ref{sec:implementation_details}). To determine the optimal $\alpha$ and analyze the method's sensitivity, we conducted a comprehensive ablation study on a held-out validation set consistent with our testing protocol. 

We evaluated $\alpha$ values ranging from $0.5$ to $0.9$ across all datasets and baselines. The results are summarized in Tables~\ref{table:Ablation1}, \ref{table:Ablation2}, and \ref{table:Ablation3}. For the main experiments reported in Section~\ref{main_results}, we selected the $\alpha$ that yielded the highest average improvement (Avg $\Delta$) on this validation set.

\textbf{Observations:} The results demonstrate a clear trade-off. An extremely high $\alpha$ (e.g., $0.9$) restricts the reweighting range, making the module overly conservative and limiting performance gains. Conversely, a very low $\alpha$ can occasionally lead to instability. We observe that intermediate values (typically $\alpha \in [0.5, 0.8]$) consistently yield the best robust accuracy. For instance, on the Biased FFHQ dataset (Table~\ref{table:Ablation2}), setting $\alpha=0.5$ for the HSSbD backbone yields a massive $+5.85\%$ average improvement, whereas $\alpha=0.9$ yields a smaller $+1.83\%$ gain. This confirms that while $\alpha$ requires tuning, the performance benefits are robust across a reasonably wide range of values.

In practice, this trade-off motivates a simple and effective selection strategy. Although extreme $\alpha$ values can lead to degraded or even negative Average $\Delta$ in certain settings, such cases are consistently identifiable on the validation set and are therefore avoided in our protocol. Importantly, the validation results exhibit a smooth trend, with performance degrading gradually rather than catastrophically outside the optimal region. As shown in Tables~\ref{table:Ablation1}–\ref{table:Ablation3}, the best-performing $\alpha$ values are drawn from a contiguous intermediate range, and small deviations around the optimum result in limited performance drop. We thus select a single $\alpha$ per method–dataset pair based on validation Average $\Delta$

\section{Conclusion}

    In this work, we introduced \textbf{Bias Enforcement (BEN)}, a novel training paradigm that reframes the training of the biased model in dual-branch debiasing frameworks. We challenged the prevailing assumption that biased models naturally converge to spurious correlations, demonstrating instead that robust debiasing requires active intervention. To this end, we proposed the \textbf{Relative Bias Score (RBS)}, a dynamic mechanism that explicitly \textbf{steers the optimization trajectory} of the biased model toward spurious local minima. 

By actively enforcing this inductive bias, BEN transforms the biased model into a highly specialized ``shortcut expert.'' This specialization ensures a cleaner separation of features, generating a high-magnitude, discriminative signal that flags bias-conflicting examples for the target model. Our extensive empirical evaluation on Colored MNIST, Biased FFHQ, and Dogs vs. Cats validates that BEN is a robust, backbone-agnostic module that consistently enhances state-of-the-art baselines. Ultimately, our findings suggest that the effective mitigation of dataset bias relies not merely on ignoring spurious correlations, but on algorithmically mastering them to guide the learning process.


 \bibliographystyle{splncs04} 
 \bibliography{refs}

@INPROCEEDINGS{Torrabla,
  author={Torralba, Antonio and Efros, Alexei A.},
  booktitle={CVPR 2011}, 
  title={Unbiased look at dataset bias}, 
  year={2011},
  }

@inproceedings{lff,
  title={Learning from Failure: Training Debiased Classifier from Biased Classifier},
  author={Junhyun Nam and Hyuntak Cha and Sungsoo Ahn and Jaeho Lee and Jinwoo Shin},
  booktitle={Advances in Neural Information Processing Systems},
  year={2020}
}

@inproceedings{ensemble,
author = {Lee, Jungsoo and Park, Jeonghoon and Kim, Daeyoung and Lee, Juyoung and Choi, Edward and Choo, Jaegul},
title = {Revisiting the importance of amplifying bias for debiasing},
year = {2023},
isbn = {978-1-57735-880-0},
publisher = {AAAI Press},
booktitle = {Proceedings of the Thirty-Seventh AAAI Conference on Artificial Intelligence and Thirty-Fifth Conference on Innovative Applications of Artificial Intelligence and Thirteenth Symposium on Educational Advances in Artificial Intelligence}
}

@inproceedings{wang2019learning,
  title     = {Learning Robust Representations by Projecting Superficial Statistics Out},
  author    = {Wang, H. and He, Z. and Lipton, Z. L. and Xing, E. P.},
  booktitle = {International Conference on Learning Representations (ICLR)},
  year      = {2019}
}

@INPROCEEDINGS{hybrid,
  author={Arora, Piyush and Mazumder, Pratik},
  booktitle={2024 IEEE/CVF Winter Conference on Applications of Computer Vision (WACV)}, 
  title={Hybrid Sample Synthesis-based Debiasing of Classifier in Limited Data Setting}, 
  year={2024}}

@inproceedings{GCE,
 author = {Zhang, Zhilu and Sabuncu, Mert},
 booktitle = {Advances in Neural Information Processing Systems},
 editor = {S. Bengio and H. Wallach and H. Larochelle and K. Grauman and N. Cesa-Bianchi and R. Garnett},
 publisher = {Curran Associates, Inc.},
 title = {Generalized Cross Entropy Loss for Training Deep Neural Networks with Noisy Labels},
 year = {2018}
}

@inproceedings{
sagawa2020distributionally,
title={Distributionally Robust Neural Networks},
author={Shiori Sagawa and Pang Wei Koh* and Tatsunori B. Hashimoto and Percy Liang},
booktitle={International Conference on Learning Representations},
year={2020}
}

@INPROCEEDINGS{kim2019learning,
  author={Kim, Byungju and Kim, Hyunwoo and Kim, Kyungsu and Kim, Sungjin and Kim, Junmo},
  booktitle={2019 IEEE/CVF Conference on Computer Vision and Pattern Recognition (CVPR)}, 
  title={Learning Not to Learn: Training Deep Neural Networks With Biased Data}, 
  year={2019}}

@inproceedings{tartaglione2021end,
  title={End: Entangling and disentangling deep representations for bias correction},
  author={Tartaglione, Enzo and Barbano, Carlo Alberto and Grangetto, Marco},
  booktitle={Proceedings of the IEEE/CVF conference on computer vision and pattern recognition},
  pages={13508--13517},
  year={2021}
}

@inproceedings{
geirhos2018,
title={ImageNet-trained {CNN}s are biased towards texture; increasing shape bias improves accuracy and robustness.},
author={Robert Geirhos and Patricia Rubisch and Claudio Michaelis and Matthias Bethge and Felix A Wichmann and Wieland Brendel},
booktitle={International Conference on Learning Representations},
year={2019}
}

@InProceedings{bahng2020rebias,
  title = 	 {Learning De-biased Representations with Biased Representations},
  author =       {Bahng, Hyojin and Chun, Sanghyuk and Yun, Sangdoo and Choo, Jaegul and Oh, Seong Joon},
  booktitle = 	 {Proceedings of the 37th International Conference on Machine Learning},
  year = 	 {2020},
  publisher =    {PMLR}
}

@article{1571417126193283840,
  author    = {LeCun, Yann and Bottou, L{\'e}on and Bengio, Yoshua and Haffner, Patrick},
  title     = {Gradient-based learning applied to document recognition},
  journal   = {Proceedings of the IEEE},
  volume    = {86},
  number    = {11},
  pages     = {2278--2324},
  year      = {1998},
  publisher = {IEEE}
}

@ARTICLE{8977347,
  author={Karras, Tero and Laine, Samuli and Aila, Timo},
  journal={IEEE Transactions on Pattern Analysis and Machine Intelligence}, 
  title={A Style-Based Generator Architecture for Generative Adversarial Networks}, 
  year={2021},
 }

@INPROCEEDINGS{9710845,
  author={Kim, Eungyeup and Lee, Jihyeon and Choo, Jaegul},
  booktitle={2021 IEEE/CVF International Conference on Computer Vision (ICCV)}, 
  title={BiaSwap: Removing Dataset Bias with Bias-Tailored Swapping Augmentation}, 
  year={2021}}

@misc{dogs-vs-cats,
    author = {Will Cukierski},
    title = {Dogs vs. Cats},
    year = {2013},
    howpublished = {\url{https://kaggle.com/competitions/dogs-vs-cats}},
    note = {Kaggle}
}

@INPROCEEDINGS{7780634,
  author={Gatys, Leon A. and Ecker, Alexander S. and Bethge, Matthias},
  booktitle={2016 IEEE Conference on Computer Vision and Pattern Recognition (CVPR)}, 
  title={Image Style Transfer Using Convolutional Neural Networks}, 
  year={2016}}

@ARTICLE{4309314,
  author={Haralick, Robert M. and Shanmugam, K. and Dinstein, Its'Hak},
  journal={IEEE Transactions on Systems, Man, and Cybernetics}, 
  title={Textural Features for Image Classification}, 
  year={1973}}

@inproceedings{Morcos2018InsightsOR,
  title={Insights on representational similarity in neural networks with canonical correlation},
  author={Ari S. Morcos and Maithra Raghu and Samy Bengio},
  booktitle={Neural Information Processing Systems},
  year={2018},
  url={https://api.semanticscholar.org/CorpusID:49271358}
}

@inproceedings{Arpit2017ACL,
  title={A Closer Look at Memorization in Deep Networks},
  author={Devansh Arpit and Stanislaw Jastrzebski and Nicolas Ballas and David Krueger and Emmanuel Bengio and Maxinder S. Kanwal and Tegan Maharaj and Asja Fischer and Aaron C. Courville and Yoshua Bengio and Simon Lacoste-Julien},
  booktitle={International Conference on Machine Learning},
  year={2017},
  url={https://api.semanticscholar.org/CorpusID:11455421}
}

@InProceedings{pmlr-v97-lee19f,
  title = 	 {Robust Inference via Generative Classifiers for Handling Noisy Labels},
  author =       {Lee, Kimin and Yun, Sukmin and Lee, Kibok and Lee, Honglak and Li, Bo and Shin, Jinwoo},
  booktitle = 	 {Proceedings of the 36th International Conference on Machine Learning},
  year = 	 {2019},
  series = 	 {Proceedings of Machine Learning Research},
  publisher =    {PMLR}
}

@INPROCEEDINGS{7780459,
  author={He, Kaiming and Zhang, Xiangyu and Ren, Shaoqing and Sun, Jian},
  booktitle={2016 IEEE Conference on Computer Vision and Pattern Recognition (CVPR)}, 
  title={Deep Residual Learning for Image Recognition}, 
  year={2016}
}

@INPROCEEDINGS{gradcam,
  author={Selvaraju, Ramprasaath R. and Cogswell, Michael and Das, Abhishek and Vedantam, Ramakrishna and Parikh, Devi and Batra, Dhruv},
  booktitle={2017 IEEE International Conference on Computer Vision (ICCV)}, 
  title={Grad-CAM: Visual Explanations from Deep Networks via Gradient-Based Localization}, 
  year={2017},
  volume={},
  number={},
  pages={618-626},
  doi={10.1109/ICCV.2017.74}}

@InProceedings{jtt,
  title = 	 {Just Train Twice: Improving Group Robustness without Training Group Information},
  author =       {Liu, Evan Z and Haghgoo, Behzad and Chen, Annie S and Raghunathan, Aditi and Koh, Pang Wei and Sagawa, Shiori and Liang, Percy and Finn, Chelsea},
  booktitle = 	 {Proceedings of the 38th International Conference on Machine Learning},
  pages = 	 {6781--6792},
  year = 	 {2021},
  editor = 	 {Meila, Marina and Zhang, Tong},
  volume = 	 {139},
  series = 	 {Proceedings of Machine Learning Research},
  month = 	 {18--24 Jul},
  publisher =    {PMLR},
  url = 	 {https://proceedings.mlr.press/v139/liu21f.html}
}

@inproceedings{debian,
  title={Discover and mitigate unknown biases with debiasing alternate networks},
  author={Li, Zhiheng and Hoogs, Anthony and Xu, Chenliang},
  booktitle={European Conference on Computer Vision},
  pages={270--288},
  year={2022},
  organization={Springer}
}

@article{triplecontrastive,
title = {Robust fairness under domain shifts: A triple-contrastive approach with learnable perturbation},
journal = {Applied Soft Computing},
volume = {201},
pages = {115617},
year = {2026},
issn = {1568-4946},
doi = {https://doi.org/10.1016/j.asoc.2026.115617},
url = {https://www.sciencedirect.com/science/article/pii/S1568494626010653},
author = {Jing Chen and Ayong Ye and Fu Liao and Qiuling Chen and Jianwei Chen},
}

@article{contrastivesurvey,
title = {Contrastive learning strategies for better image classification with imbalanced datasets},
journal = {Applied Soft Computing},
volume = {190},
pages = {114450},
year = {2026},
issn = {1568-4946},
doi = {https://doi.org/10.1016/j.asoc.2025.114450},
url = {https://www.sciencedirect.com/science/article/pii/S1568494625017636},
author = {Sudipta Roy and Rohit Jadhav and Tanushree Meena}
}

@article{fosteringfairness,
title = {Fostering fairness in image classification through awareness of sensitive data},
journal = {Applied Soft Computing},
volume = {175},
pages = {113090},
year = {2025},
issn = {1568-4946},
doi = {https://doi.org/10.1016/j.asoc.2025.113090},
url = {https://www.sciencedirect.com/science/article/pii/S1568494625004016},
author = {Ivona Colakovic and Sašo Karakatič}
}

@article{ssdgdomain,
title = {A self-adaptive framework of reducing domain bias under distribution shift for semi-supervised domain generalization},
journal = {Applied Soft Computing},
volume = {175},
pages = {113087},
year = {2025},
issn = {1568-4946},
doi = {https://doi.org/10.1016/j.asoc.2025.113087},
url = {https://www.sciencedirect.com/science/article/pii/S1568494625003989},
author = {Liangqing Hu and Zuqiang Meng}
}

@article{ganbias,
title = {Wearing myopia glasses on GANs: Mitigating bias for pre-trained Generative Adversarial Networks via online prior perturbation},
journal = {Applied Soft Computing},
volume = {166},
pages = {112133},
year = {2024},
issn = {1568-4946},
doi = {https://doi.org/10.1016/j.asoc.2024.112133},
url = {https://www.sciencedirect.com/science/article/pii/S1568494624009074},
author = {Qiuling Chen and Ayong Ye and Guohua Ye and Chuan Huang}
}

@article{recidivismxai,
title = {Bias mitigation in machine learning models for recidivism using explainable AI},
journal = {Applied Soft Computing},
volume = {201},
pages = {115520},
year = {2026},
issn = {1568-4946},
doi = {https://doi.org/10.1016/j.asoc.2026.115520},
url = {https://www.sciencedirect.com/science/article/pii/S1568494626009683},
author = {Aagnya Mistry and Jaiwin Mehta and Ankit Datta and Agam Kamdar and Neha Katre and Sweedle Machado}
}

@article{fairrecedge,
title = {Disentangling popularity and quality: An edge classification approach for fair recommendation},
journal = {Applied Soft Computing},
volume = {201},
pages = {115619},
year = {2026},
issn = {1568-4946},
doi = {https://doi.org/10.1016/j.asoc.2026.115619},
url = {https://www.sciencedirect.com/science/article/pii/S1568494626010677},
author = {Nemat Gholinejad and Mostafa {Haghir Chehreghani}}
}

@article{dualdisentangle,
title = {Dynamic environment adaptive online learning with fairness awareness via dual disentanglement},
journal = {Applied Soft Computing},
volume = {174},
pages = {112975},
year = {2025},
issn = {1568-4946},
doi = {https://doi.org/10.1016/j.asoc.2025.112975},
url = {https://www.sciencedirect.com/science/article/pii/S1568494625002868},
author = {Qiuling Chen and Ayong Ye and Chuan Huang and Fengyu Wu}
}

@article{gasmote,
title = {Deep convolutional neural networks with genetic algorithm-based synthetic minority over-sampling technique for improved imbalanced data classification},
journal = {Applied Soft Computing},
volume = {156},
pages = {111491},
year = {2024},
issn = {1568-4946},
doi = {https://doi.org/10.1016/j.asoc.2024.111491},
url = {https://www.sciencedirect.com/science/article/pii/S1568494624002655},
author = {Suja A. Alex and J. {Jesu Vedha Nayahi} and Sanaa Kaddoura}
}

@article{cau2ensemble,
title = {A clustering-based adaptive undersampling ensemble method for highly unbalanced data classification},
journal = {Applied Soft Computing},
volume = {159},
pages = {111659},
year = {2024},
issn = {1568-4946},
doi = {https://doi.org/10.1016/j.asoc.2024.111659},
url = {https://www.sciencedirect.com/science/article/pii/S1568494624004332},
author = {Xiaohan Yuan and Chuan Sun and Shuyu Chen}
}

@InProceedings{modad,
    author    = {Pastore, Vito Paolo and Ciranni, Massimiliano and Marinelli, Davide and Odone, Francesca and Murino, Vittorio},
    title     = {Looking at Model Debiasing through the Lens of Anomaly Detection},
    booktitle = {Proceedings of the Winter Conference on Applications of Computer Vision (WACV)},
    month     = {February},
    year      = {2025},
    pages     = {2548-2557}
}






\end{document}